\documentclass[10pt,twocolumn,letterpaper]{article}

\usepackage[pagenumbers]{cvpr} 

\def\includesupplementary{1}

\usepackage[T1]{fontenc}
\usepackage{graphicx}
\usepackage{booktabs}
\usepackage{multirow}
\usepackage{xspace}
\usepackage{amsmath}
\usepackage{amssymb}
\usepackage{caption}
\usepackage{placeins}
\newcommand{\ours}{PartBloom\xspace}
\newcommand{\genbench}{Toys4K-40\xspace}
\newcommand{\tinybench}{Tiny200\xspace}
\newcommand{\physxbench}{PartVerse100\xspace}
\newcommand{\suppref}[1]{\ifdefined\includesupplementary\cref{#1}\else the supplement\fi}
\makeatletter
\renewcommand\paragraph{\@startsection{paragraph}{4}{\z@}{1.5ex \@plus .5ex \@minus .2ex}{-1em}{\normalfont\normalsize\bfseries}}
\makeatother

\usepackage{tikz}
\usetikzlibrary{fadings}
\definecolor{pbblue}{HTML}{60A5FA}
\definecolor{pbpurple}{HTML}{A78BFA}
\definecolor{pbpink}{HTML}{F472B6}
\definecolor{pbpetal}{HTML}{D6457A}
\definecolor{pbcenter}{HTML}{FFD166}
\newsavebox{\pbwordbox}
\newcommand{\pbflower}{%
  \tikz[baseline=0.12em,x=0.028em,y=0.028em]{%
    \path[use as bounding box] (3,3) rectangle (29,29);
    \fill[pbpetal] (16,9) circle (6);
    \fill[pbpetal,opacity=.8] (23,16) circle (6);
    \fill[pbpetal,opacity=.65] (16,23) circle (6);
    \fill[pbpetal,opacity=.8] (9,16) circle (6);
    \fill[pbcenter] (16,16) circle (3.2);
  }%
}
\newcommand{\pbtitleword}{%
  \textcolor{pbblue}{P}%
  \textcolor{pbpurple!25!pbblue}{a}%
  \textcolor{pbpurple!50!pbblue}{r}%
  \textcolor{pbpurple!75!pbblue}{t}%
  \textcolor{pbpurple}{B}%
  \textcolor{pbpink!25!pbpurple}{l}%
  \textcolor{pbpink!50!pbpurple}{o}%
  \textcolor{pbpink!75!pbpurple}{o}%
  \textcolor{pbpink}{m}%
}

\definecolor{cvprblue}{rgb}{0.21,0.49,0.74}
\usepackage[pagebackref,breaklinks,colorlinks,allcolors=cvprblue]{hyperref}

\def\confName{CVPR}
\def\confYear{2027}

\title{\texorpdfstring{\pbflower\hspace{0.25em}\pbtitleword}{PartBloom}: Structure First, Detail Blooms}

\author{%
\textbf{Yuanbo Lyu}\textsuperscript{1,*}\quad
\textbf{Zhiheng Li}\textsuperscript{1,*}\quad
\textbf{Saining Zhang}\textsuperscript{1,2,*,\ensuremath{\dagger}}\quad
\textbf{Junhao Chen}\textsuperscript{1}\quad
\textbf{Hao Zhao}\textsuperscript{1}\\[4pt]
{\normalsize\textsuperscript{1}Tsinghua University\quad
\textsuperscript{2}Nanyang Technological University}\\[4pt]
{\normalsize\urlstyle{same}Project Page: \url{https://brain-labbb.github.io/partbloom-page/}}
}
\hypersetup{pdfauthor={Yuanbo Lyu, Zhiheng Li, Saining Zhang, Junhao Chen, Hao Zhao}}

\begin{document}
\twocolumn[{%
\renewcommand\twocolumn[1][]{#1}%
\maketitle
\begin{center}
\vspace{-6pt}
\includegraphics[width=0.92\linewidth]{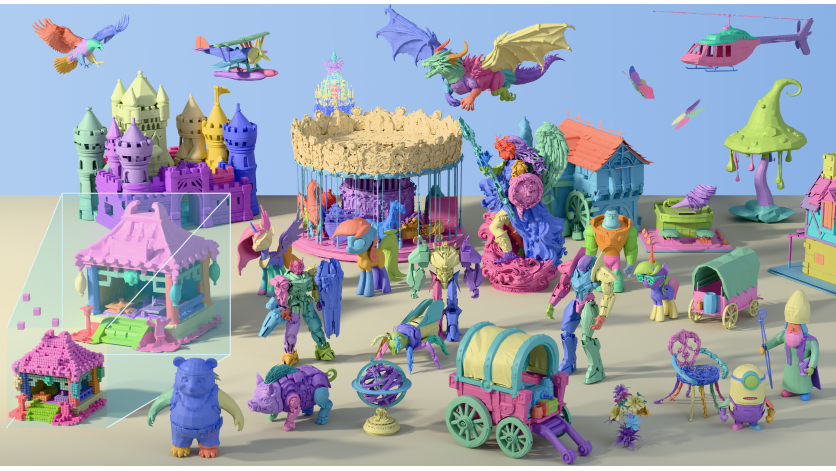}
\vspace{-8pt}
\captionof{figure}{\textbf{PartBloom.} An illustration of diverse 3D assets with explicit part structure. Colors distinguish individual parts.}
\label{fig:teaser}
\end{center}%
}]
\begingroup
\renewcommand{\thefootnote}{\fnsymbol{footnote}}
\footnotetext[1]{Equal contribution.}
\footnotetext[2]{Corresponding author.}
\endgroup
\begin{abstract}
Generating high-quality 3D assets with explicit part structure from a single image remains challenging. Existing part-aware generation and decomposition methods often require subsequent completion to recover hidden part geometry or exhibit limited generalization across diverse object structures. Recent advances in agentic 3D modeling enable flexible semantic decomposition and structural planning, but generating detailed geometry and high-fidelity appearance through programmatic operations remains challenging. We introduce PartBloom, a framework that combines the structural reasoning of an LLM agent with pretrained 3D generative priors. The agent plans semantic parts and constructs coarse geometry through programmable voxel operations, iteratively reviewing and repairing the results using visual feedback. A generative refinement stage then enriches geometry and appearance while preserving part identities and structure, followed by fused decoding into separate, closed part meshes. Extensive experiments demonstrate that PartBloom achieves strong part-level structural accuracy while preserving the visual fidelity of the underlying 3D generative model.
\end{abstract}

\section{Introduction}
\label{sec:intro}
\begin{figure}[t]
    \centering
    \includegraphics[width=\columnwidth]{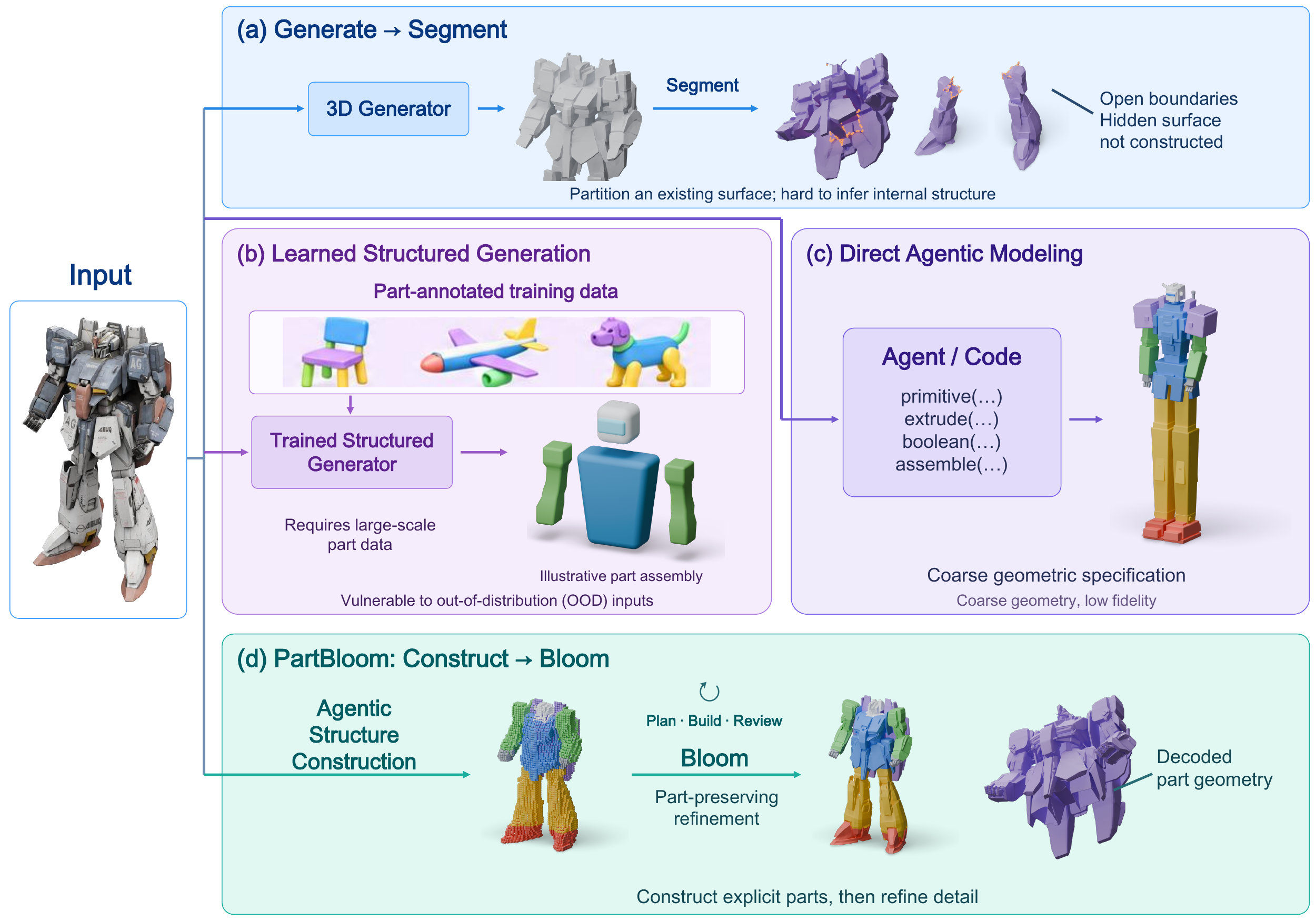}
    \vspace{-18pt}
    \caption{\textbf{Comparison of approaches to structured 3D asset creation.} (a) Generate-then-segment partitions an existing surface, leaving hidden part surfaces to be completed. (b) Learned structured generation acquires part priors from part-annotated training data. (c) Direct agentic modeling specifies geometry through code, enabling explicit part construction but often producing coarse shapes. (d) PartBloom constructs and reviews explicit part geometry with an agent, then adds detail through part-preserving generative refinement and decodes separate part meshes.}
    \vspace{-18pt}
    \label{fig:paradigm_comparison}
\end{figure}

Advances in 3D generative models have enabled the creation of assets with increasingly detailed geometry and high-fidelity appearance~\cite{trellis,clay,hunyuan3d21,hi3dgen,ultrashape,trellis2}.
However, supporting downstream applications such as part-level editing~\cite{weng2026feedforward3deditinglearns,li2025voxhammertrainingfreeprecisecoherent,chi2026vinedresser3dagentictextguided3d,wang2024gaussianeditorediting3dgaussians}, rigging~\cite{zhang2025modelrigalldiverse,xu2020rignetneuralriggingarticulated}, and animation~\cite{song2025puppeteerriganimate3d,gong2026mocapanythingunified3dmotion} requires organizing objects into distinct semantic parts with complete geometry.

As illustrated in Fig.~\ref{fig:paradigm_comparison}, existing approaches pursue three main routes to creating structured 3D assets~\cite{holopart,partcrafter,threedcodeverse}.
Generate-then-segment methods partition an existing object surface and typically require an additional completion stage to recover occluded part surfaces and internal geometry~\cite{p3sam,sampart3d,sam3dpart,hitops,partllm,segvigen,alchemy,holopart,xpart}.
Direct part generation methods learn structural priors from large amounts of part-annotated training data, but their limited generalization can lead to over-segmentation, under-segmentation, or incorrect part assignments across complex and diverse object structures~\cite{partcrafter,partpacker,flexpart,omnipart,physxomni}.
Recent agentic 3D modeling methods offer flexible semantic decomposition and structural planning, yet producing detailed geometry and high-fidelity appearance through programmatic modeling operations remains challenging~\cite{blenderalchemy,blenderllm,threedcodeverse,gpt6astra,gemini4argon,claudeopus55}.

To address this challenge, we draw inspiration from recent work on code-driven world modeling and video generation~\cite{codeworldmodel,codevideomodel,mundo,cocodeworld,bwmforge,chen2026videomodelsnative4d}.
These approaches connect explicit control over scene structure and dynamics with visual synthesis through proxy representations.
In agent-driven pipelines, language models use planning, reasoning, and coding to construct executable scene proxies, while video generative models condition on their rendered outputs to synthesize detailed, high-fidelity videos.
This motivates a question: can we combine the structural planning capabilities of large language models with the geometry and texture priors of 3D generative models to achieve native part-aware 3D generation with explicit structure and high-fidelity detail?

We introduce \textbf{PartBloom}, an agentic framework organized around the principle \emph{structure first, detail blooms}.
Given a single image, PartBloom first obtains a shape reference from a pretrained 3D generative model.
A multimodal language agent then plans semantic parts and constructs their complete geometry through programmable voxel operations, including occluded regions and functional cavities.
An iterative planning, building, and review process enables the agent to inspect and repair the part structure.
The subsequent Bloom stage refines the geometry using a pretrained 3D generative prior, preserving part identities through part protection and label propagation while synthesizing detail within a shared structured latent.
Finally, fused decoding combines the whole-object surface with part-specific geometry to extract separate, closed part meshes, followed by shared texture baking for consistent appearance.

We evaluate \ours on 300 objects from PartObjaverse-Tiny~\cite{sampart3d} and PartVerse~\cite{copart} for part geometry, and 40 structurally complex Toys4K~\cite{toys4k} objects for whole-object fidelity. Under the mask-conditioned part evaluation, \ours achieves the best mean Chamfer distance, voxel IoU, and box IoU on both datasets, reducing part Chamfer distance by 34.5\% and 38.0\% relative to the strongest baseline, OmniPart (\cref{tab:part}). On whole-object generation, \ours maintains image consistency and visual quality comparable to TRELLIS while producing separate, closed parts, and outperforms the evaluated code-based agents. Ablations further show that explicit construction improves part geometry, generative refinement adds geometric detail while retaining the part layout, and fused decoding reduces seams between neighboring parts.

Our contributions are threefold:
\begin{itemize}
  \item We introduce \textbf{PartBloom}, an agentic framework for native part-aware 3D generation that combines semantic planning, programmable voxel construction, and visual review to build explicit part geometry, including occluded regions and functional cavities.
  \item We develop Bloom, a part-preserving generative refinement stage that carries part identities through a pretrained 3D generative prior, together with fused decoding that produces separate, closed meshes while maintaining a coherent assembled surface.
  \item We demonstrate improved part-level geometric accuracy and whole-object fidelity comparable to the underlying 3D generator across three datasets, with ablations validating the roles of structural construction, generative refinement, and fused decoding.
\end{itemize}

\section{Related Work}
\label{sec:related}

\paragraph{3D Part Generation.}
Existing methods obtain parts either by decomposing meshes or by generating them directly. Segmentation methods partition existing surfaces into semantic components~\cite{sampart3d,p3sam}, while decomposition-and-completion pipelines recover hidden geometry to produce complete parts~\cite{holopart,xpart}. Their outputs, therefore, depend on both the initial mesh and subsequent completion.

Direct generators learn compositional representations and spatial conditions to synthesize coherent part meshes~\cite{partcrafter,copart,partpacker,flexpart,omnipart}, but their generalization depends on the coverage of part-annotated training data. PartBloom explicitly plans and constructs complete part volumes, then refines them with a pretrained 3D prior while preserving part identities.

\paragraph{Language Agents for 3D Modeling.}
Language agents support 3D creation through generative tool orchestration, program editing, and code-based modeling~\cite{idea23d,lyu2026rfwaagenticproceduralgeneration,blenderalchemy,blenderllm}, with PhysX-Omni extending VLM-based generation to simulation-ready assets~\cite{physxomni}. Advances in LLM coding capabilities~\cite{gpt56sol,gpt6astra,gemini4argon,claudeopus55} enable frameworks such as Procedura and 3DCodeVerse to combine procedural construction with execution checks and visual feedback~\cite{procedura,threedcodeverse}. Nevertheless, intricate geometry and high-fidelity appearance remain challenging for code-based modeling. PartBloom uses LLMs for structural planning and explicit part construction, while a 3D generative prior supplies geometric detail and appearance.

\paragraph{Sparse-Voxel-Based 3D Generation.}
Sparse voxel hierarchies and octree latents enable scalable 3D synthesis~\cite{xcube,octfusion}. TRELLIS associates structured latents with sparse voxels to generate both 3D Gaussians and meshes~\cite{trellis}. Direct3D-S2, Sparc3D, Ultra3D, and Hi3D v1.0 further advance high-resolution geometry generation and refinement through sparse representations~\cite{direct3ds2,sparc3d,ultra3d,hi3d}, while TRELLIS.2 extends this route to detailed geometry and PBR materials~\cite{trellis2}. Building on this ecosystem, PartBloom uses labeled voxel volumes to connect agentic part construction with generative refinement, preserving part ownership through mesh decoding.

\section{Method}
\label{sec:method}

\begin{figure*}[t]
  \centering
  \includegraphics[width=\textwidth]{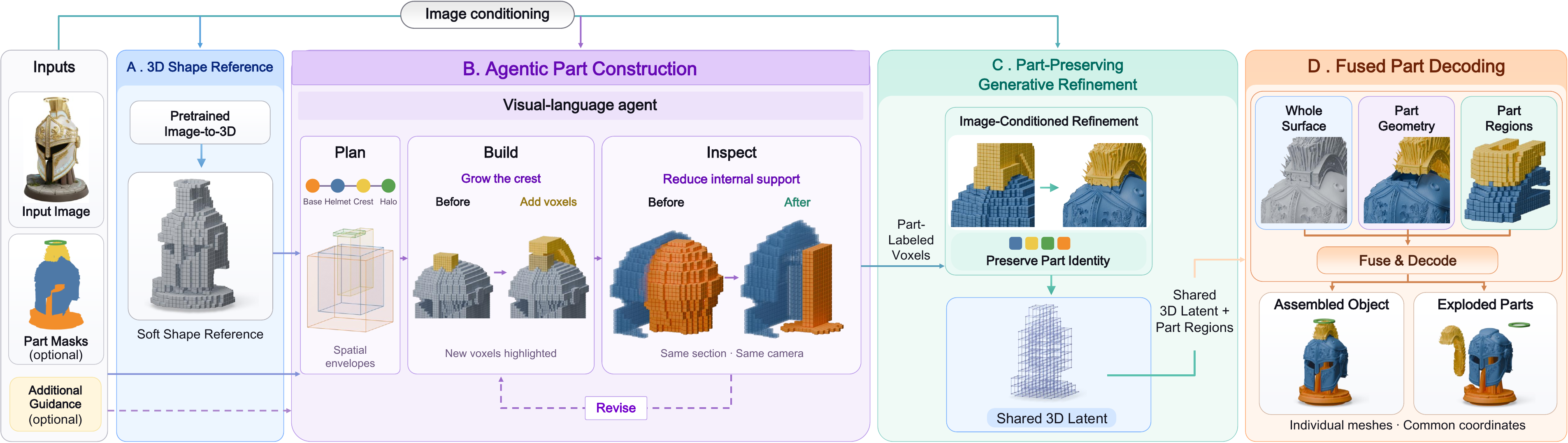}
  \vspace{-18pt}
  \caption{\textbf{Overview of \ours.} A generative image-to-3D model first provides a coarse shape reference. An LLM agent
  plans the semantic parts of the object, builds every part on a voxel canvas with programmable voxel operations and
  repairs the result from rendered feedback. Bloom then refines the part-labeled voxels with the generative prior while
  keeping every part's identity, and fused decoding turns the shared latent into one closed mesh per part.}
  \vspace{-14pt}
  \label{fig:pipeline}
\end{figure*}

Given a single image $I$, \ours produces parts $\{(n_k, \pi_k, m_k, \mathcal{M}_k)\}_{k=1}^{K}$ with a semantic name
$n_k$, a parent $\pi_k$, a motion $m_k$ relative to the parent (fixed, sliding or revolving) and a closed, textured mesh
$\mathcal{M}_k$. The parts share one frame and form the assembled object. Each part is complete, including regions that are
occluded in $I$ or hidden inside other parts, such as the box behind a drawer front.

\ours follows the principle \emph{structure first, detail blooms} (\cref{fig:pipeline}): the part structure is decided
explicitly on a coarse voxel grid $\Omega=\{0,\dots,63\}^3$, where it can be edited and inspected, and a pretrained 3D
generative model then adds geometry and appearance without changing which part a region belongs to. We build on
TRELLIS~\cite{trellis}, whose two stages match this split: a sparse structure (SS) stage generates a $64^3$ occupancy through
an SS-VAE latent, and a structured-latent (SLat) stage attaches local latents to the occupied voxels, decoded into a mesh or
3D Gaussians~\cite{3dgs}.

\subsection{Generative Shape Reference}
\label{sec:method_reference}

We run the image-to-3D model on $I$ and keep its occupancy $O_{\text{ref}}\subseteq\Omega$ and nine renders of its
Gaussian decoding. The reference supplies what a single image lacks: the scale, proportions and depth of the object. After
the agent states which side faces the camera, $O_{\text{ref}}$ is rotated by a multiple of $90^\circ$ about the vertical axis
into the canvas frame. The reference is \emph{soft}: it guides and scores construction (\cref{sec:method_agent}), the
agent may deviate where it contradicts the image, and the later refinement never reads it.

\subsection{Agentic Part Construction}
\label{sec:method_agent}

\begin{figure}[t]
  \centering
  \includegraphics[width=\columnwidth]{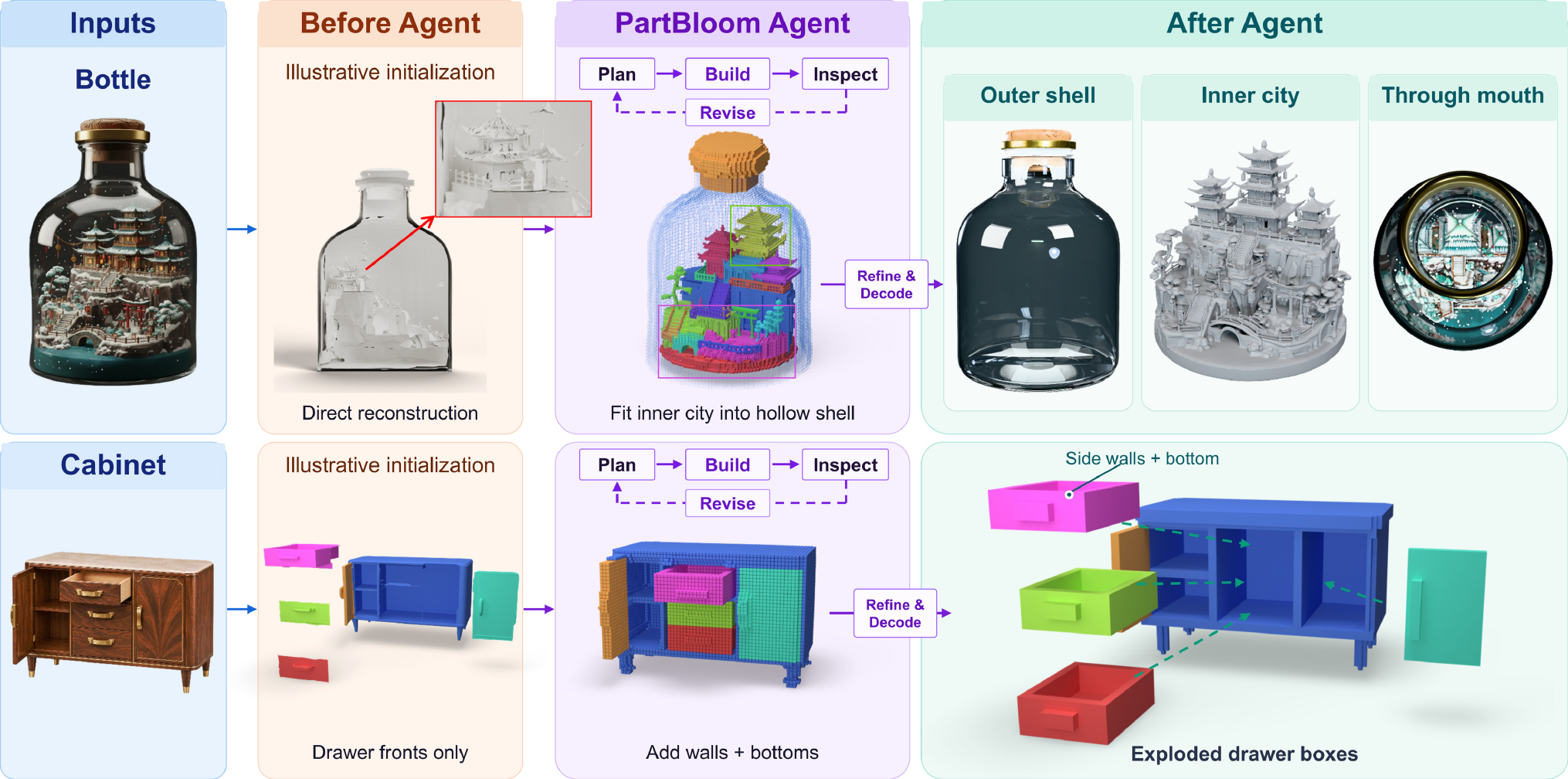}
  \vspace{-18pt}
  \caption{\textbf{Constructing hidden geometry.} Direct reconstruction fuses the inner city into the bottle and yields only
  drawer fronts for the cabinet. The agent fits the inner city inside a hollow bottle shell and adds side walls and bottoms
  behind the drawer fronts. Refinement and decoding yield separate meshes for the shell, the inner city and each drawer box.}
  \vspace{-14pt}
  \label{fig:inner_geometry}
\end{figure}

A multimodal LLM builds the part structure in three roles that share the canvas: a \emph{Planner} decides the parts, a
\emph{Builder} edits voxels, and a \emph{Reviewer} compares the result with the image.

\paragraph{Part planning.}
From $I$ and the reference renders, the Planner outputs a part graph. Each part has a name, parent, function, motion,
connections, openings that must stay empty, a geometric description, and an \emph{amodal} bounding box
$B_k\subseteq\Omega$: its extent as a stand-alone object, including hidden portions such as a neck that continues into the
torso. An independent audit checks the plan for missing, merged, over-split and mislocated parts and returns it for
revision (at most two rounds); it may also request repairing an existing part, so that missing geometry does not become an
extra part.

\paragraph{Programmable voxel construction.}
The Builder constructs the parts one at a time with two tools, one that applies a batch of voxel operations and one that
reports the voxel count and bounding box of every part. \emph{Free-form primitives} (extruded polygons, brushes,
ellipsoids, moves and clears, each in add, erase or intersect mode) build what the reference cannot provide: hidden and
interior structure, thin parts and openings. \emph{Reference operations} copy the visible shape of the reference instead of
re-drawing it: \texttt{target\_fill} fills a box with the voxels of $O_{\text{ref}}$, \texttt{target\_shell} only with its
outer layers for hollow parts, and \texttt{target\_trim} removes part voxels far from $O_{\text{ref}}$.
To produce complete and structurally coherent parts, construction is guided by four geometric constraints: amodal completeness, functional interiors, detail-preserving voxel ownership, and intra-part connectivity.
\emph{(i) Amodal completeness}: every part is built as the complete object it would be when detached.
\emph{(ii) Functional interiors}: a moving part gets the interior it needs, \eg a box behind a drawer front, its motion
space is kept empty, and walls are at least two voxels thick.
As illustrated in \cref{fig:inner_geometry}, the agent constructs hidden interior geometry, including a city inside a hollow bottle and the side walls and bottoms of cabinet drawers.
\emph{(iii) Detail-first ownership}: every voxel belongs to exactly one part; a shared voxel goes to the finer part (the
child, otherwise the part with the smaller box), so the parent is carved around the detail regardless of drawing order.
\emph{(iv) Connectivity}: every part is a single face-connected component; a part that splits is returned to the Builder,
and remaining fragments are merged into the adjacent part.
The Builder is asked to fill each part with several small boxes that hug its shape, one per limb segment, face or tier, so that the
part ends where it ends in the image.

\paragraph{Review and repair.}
The canvas is rendered from several views, together with silhouette overlays against $O_{\text{ref}}$ in three orthographic
views. The Reviewer compares them with $I$ and lists concrete problems, which the Builder fixes (at most two rounds). Each
round is scored by its fit to the reference,
\begin{equation}
  F = \tfrac12\,\overline{\mathrm{IoU}}_{\text{sil}} + \tfrac12\,\frac{2\,c\,p}{c+p},
  \label{eq:fit}
\end{equation}
where $\overline{\mathrm{IoU}}_{\text{sil}}$ is the mean silhouette IoU over the three views, $c$ the fraction of the
reference's two-voxel outer layer covered by the canvas, and $p$ the fraction of canvas voxels within one voxel of the
reference. Only the outer envelope enters $F$, so hidden structure is not penalized. If a round lowers $F$, the canvas reverts to the best round,
and the failed change is reported to the next round. The output is a set of disjoint part volumes
$\{V_k\}_{k=1}^{K}\subseteq\Omega$ with the part graph.

\subsection{Bloom: Generative Part Refinement}
\label{sec:method_bloom}

The agent's voxels have the right parts in the right places but are blocky. Bloom refines them with the generative prior
in three steps.

\paragraph{Partial structure re-noising.}
We encode $U=\bigcup_k V_k$ with the SS-VAE encoder, $\mathbf{z}_0=\mathcal{E}(U)$, and noise it to an intermediate time
$t_0$ of the rectified-flow~\cite{rectifiedflow} schedule, as in SDEdit~\cite{sdedit},
\begin{equation}
  \mathbf{z}_{t_0} = (1-t_0)\,\mathbf{z}_0 + \bigl(\sigma_{\min} + (1-\sigma_{\min})\,t_0\bigr)\,\boldsymbol{\epsilon},
  \qquad \boldsymbol{\epsilon}\sim\mathcal{N}(\mathbf{0},\mathbf{I}).
  \label{eq:renoise}
\end{equation}
Integrating the image-conditioned SS flow from $t_0$ to $0$ and decoding gives a refined occupancy $\tilde U$. With
$t_0=0.65$ the prior keeps the agent's layout while correcting proportions and adding surface detail (12 steps,
classifier-free guidance~\cite{cfg} of 5 for $t\in[t_0/2,\,t_0]$). Three seeds give three candidates.

\paragraph{Part protection and label propagation.}
The prior may erode unexpected structure such as small parts, thin walls and cavities. We therefore restore removed agent
voxels: all of them for small parts (under 5\% of the agent voxels), and all but the object's outermost layer, where
rounding is legitimate, for large parts. Bloom can thus reshape the surface but not delete the part structure. Voxels of
$\tilde U$ that were agent voxels keep their agent label, and newly added voxels are labeled by growing neighboring labels, giving
$\ell:\tilde U\to\{1,\dots,K\}$; over 93\% of the refined voxels inherit their label directly.

\paragraph{Shared structured latent.}
We sample a single SLat on all of $\tilde U$, conditioned on $I$, which keeps geometry and appearance consistent across part
boundaries.

\subsection{Fused Part Decoding}
\label{sec:method_decode}

Decoding the shared latent as a whole gives a seamless surface but merges the parts and loses hidden structure; decoding
each part separately keeps that structure but leaves cracks at the seams. We combine both. With signed distance fields
that are negative inside, part $k$ is the zero level set of
\begin{equation}
  d_k = \max\bigl(\min(d_{\text{whole}},\, d_{\text{own},k}),\; d_{\text{reg},k} - \delta\bigr),
  \label{eq:fused}
\end{equation}
where $d_{\text{whole}}$ is decoded from the full SLat, $d_{\text{own},k}$ from its entries with $\ell=k$, and
$d_{\text{reg},k}$ is the distance field of the part's region (its labeled and agent voxels, smoothed with $\sigma=2$ and
dilated by $\delta=1.5$ cells of the $256^3$ decoding grid). The union adds the part's own, possibly hidden, geometry to the
shared surface, and the intersection cuts out the part. Every part thus takes the whole-object surface where it is visible
and is closed by its region boundary where it cuts through solid material, \eg at contact faces, so that each part is an
independent closed mesh.

\begin{figure*}[!t]
  \centering
  \includegraphics[width=\textwidth]{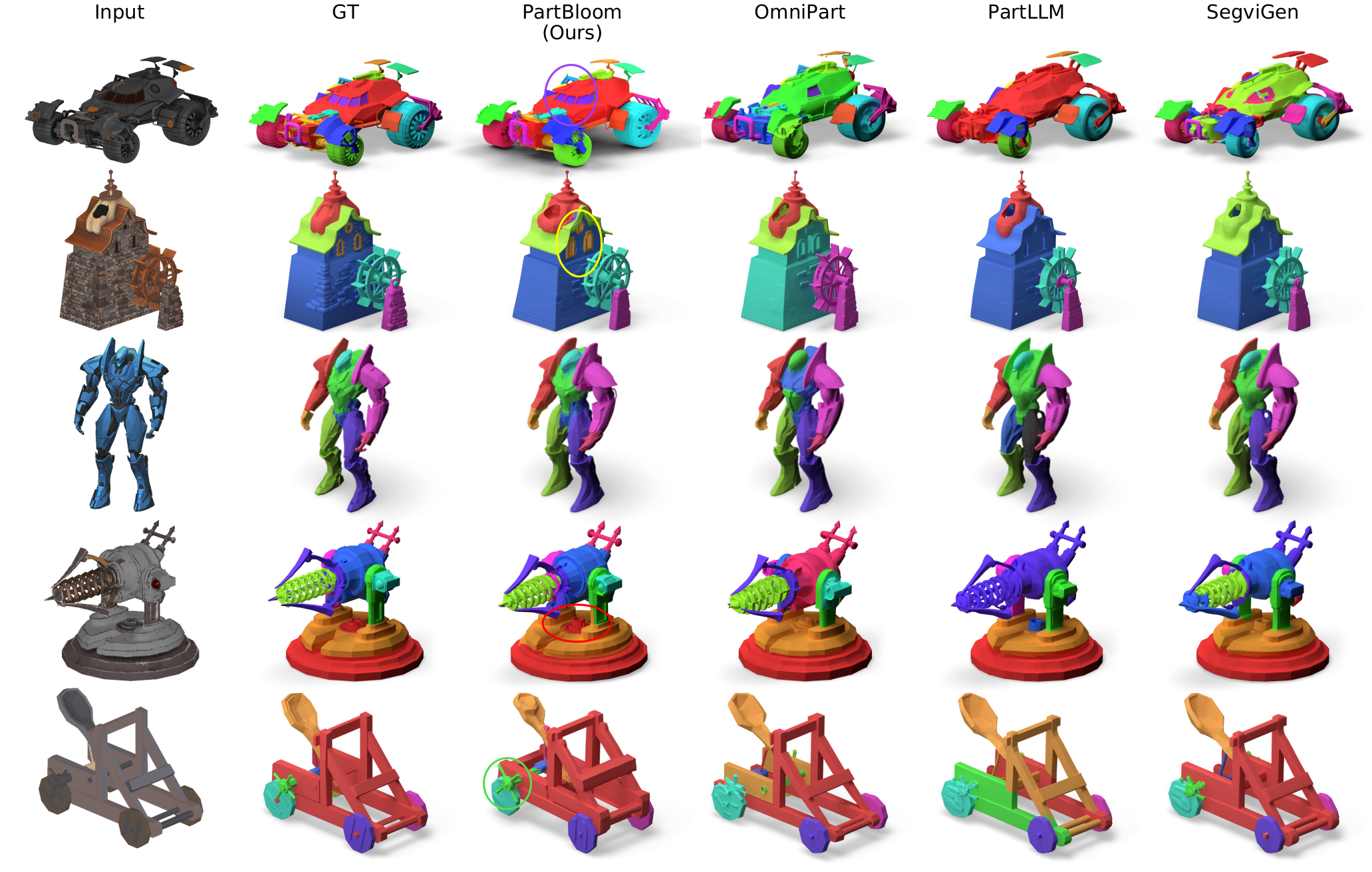}
  \vspace{-18pt}
  \caption{\textbf{Qualitative part-aware generation.} Colors distinguish parts. Circles mark parts that \ours
  separates correctly and the baselines miss or split incorrectly.}
  \vspace{-10pt}
  \label{fig:qualitative}
\end{figure*}

\subsection{Candidate Selection and Texturing}
\label{sec:method_select}

Each Bloom candidate is decoded, rendered as an assembly and an exploded view, and annotated with the number of closed
parts, of parts broken into pieces, and the fraction of agent voxels lost; the Reviewer selects one among anonymized
candidates in random order. For appearance, we decode the selected SLat into 3D Gaussians, render 100 views at $1024^2$,
and bake the texture once with the procedure of TRELLIS~\cite{trellis} into a $2048^2$ UV atlas shared by all part meshes,
which is then split by part. Faces visible from no view, such as the sides of a closed drawer, take the dominant color of
their part. The shared texture keeps color continuous across parts.

\subsection{Optional Part-Mask Conditioning}
\label{sec:method_mask}

When the input-view part partition is given as 2D masks, as in part-segmentation benchmarks, \ours uses it only as a
constraint on the agent. The masks are shown to all three roles as a tinted, numbered sheet with a zoomed tile and size
statistics per region. The Planner assigns each part a mask identifier and must normally create one part per mask; a check in code sends conflicts back to the
Planner (at most three attempts) and replaces the audit. Masks whose largest 8-connected piece is under 20 pixels are
merged into the nearest part. No 3D ground truth is used.

\begin{table*}[!t]
\centering
\caption{Part-level structure comparison on PartObjaverse-Tiny (\tinybench) and PartVerse (\physxbench). Cond. lists each method's full input;
GT masks are visible part masks, and GT count is the complete part count. The second group uses a shared TRELLIS whole mesh; HoloPart and X-Part additionally use
P3-SAM initialization. Part CD is unscaled; IoU$_V$ and IoU$_B$ denote surface voxel and 3D box IoU. Objects on which a method fails (FlexPart 22, PartCrafter 29, HoloPart 2) are excluded from its averages. Best in
\textbf{bold}, second best \underline{underlined}.}
 \vspace{-8pt}
\label{tab:part}
\small
\setlength{\tabcolsep}{3.7pt}
\begin{tabular}{@{}llrrrrrr@{}}
\toprule
\multirow{2}{*}{Method} & \multirow{2}{*}{Cond.} & \multicolumn{3}{c}{PartObjaverse-Tiny} & \multicolumn{3}{c}{PartVerse} \\
\cmidrule(lr){3-5} \cmidrule(lr){6-8}
 & & Part CD $\downarrow$ & Part IoU$_V$ $\uparrow$ & Part IoU$_B$ $\uparrow$
   & Part CD $\downarrow$ & Part IoU$_V$ $\uparrow$ & Part IoU$_B$ $\uparrow$ \\
\midrule
\multicolumn{8}{@{}l}{\textit{Part-native generation}} \\
PartCrafter~\cite{partcrafter} & RGB + GT count & 0.4552 & 0.0882 & 0.1443 & 0.4092 & 0.1010 & 0.1602 \\
PartPacker~\cite{partpacker} & RGB & 0.3272 & 0.1615 & 0.2364 & 0.3084 & 0.1927 & 0.2472 \\
FlexPart~\cite{flexpart} & RGB + GT mask & 0.3576 & 0.1142 & 0.2318 & 0.3082 & 0.1445 & 0.2692 \\
OmniPart~\cite{omnipart} & RGB + GT mask & \underline{0.1883} & \underline{0.2584} & \underline{0.3937} & \underline{0.1371} & \underline{0.3552} & \underline{0.4891} \\
\midrule
\multicolumn{8}{@{}l}{\textit{Whole-mesh segmentation and completion}} \\
SAM3D-Part~\cite{sam3dpart} & RGB + GT mask & 0.2684 & 0.1670 & 0.2885 & 0.2124 & 0.2032 & 0.3252 \\
HiToPS~\cite{hitops} & RGB & 0.2541 & 0.1561 & 0.2401 & 0.1939 & 0.2206 & 0.2860 \\
PartLLM~\cite{partllm} & RGB & 0.2630 & 0.2221 & 0.3222 & 0.2285 & 0.2831 & 0.3599 \\
SegviGen~\cite{segvigen} & RGB + GT mask & 0.2654 & 0.2061 & 0.2656 & 0.2129 & 0.2784 & 0.3192 \\
Alchemy~\cite{alchemy} & RGB + GT mask & 0.2643 & 0.1927 & 0.2341 & 0.1936 & 0.2925 & 0.3134 \\
HoloPart~\cite{holopart} & RGB & 0.3015 & 0.1745 & 0.2557 & 0.2036 & 0.2558 & 0.3302 \\
X-Part~\cite{xpart} & RGB & 0.2980 & 0.1859 & 0.2616 & 0.2045 & 0.2760 & 0.3403 \\
\midrule
\textbf{PartBloom (Opus 5.5)} & RGB + GT mask & \textbf{0.1233} & \textbf{0.2758} & \textbf{0.4438} & \textbf{0.0850} & \textbf{0.3558} & \textbf{0.5292} \\
\bottomrule
\end{tabular}
 \vspace{-10pt}
\end{table*}

\section{Experiments}
\label{sec:exp}

We evaluate \ours on two tasks. \emph{Part-aware generation} (\cref{sec:exp_part}) measures how well the generated parts
match annotated ground-truth parts. \emph{Full-object generation} (\cref{sec:exp_gen}) measures the quality and image
consistency of the assembled asset, where \ours competes with monolithic image-to-3D models and with LLM agents that
model objects in code. \Cref{sec:exp_ablation} analyzes the components of \ours.

\subsection{Implementation Details}
\label{sec:exp_impl}

The agent is Claude Opus~5.5~\cite{claudeopus55}. The generative model is TRELLIS-image-large~\cite{trellis}, used both for the shape reference
and for Bloom; part protection, fused decoding and texturing follow \cref{sec:method}.
Execution settings and candidate budgets are provided in \suppref{sec:supp_agent_settings}.
The tasks use different decomposition instructions. For full-object
generation the Planner uses an image-driven rule: keep all the geometry the image requires, and prefer fewer, coherent
parts when they represent that geometry equally well. The shape
reference uses seed~1, the same seed as the TRELLIS baseline. For the part benchmark, the Planner splits an object into
first-level named parts, following the annotation convention of PartObjaverse-Tiny~\cite{sampart3d}, and the input-view
part masks are used as described in \cref{sec:method_mask}.

\begin{figure*}[!t]
  \centering
  \includegraphics[width=\textwidth]{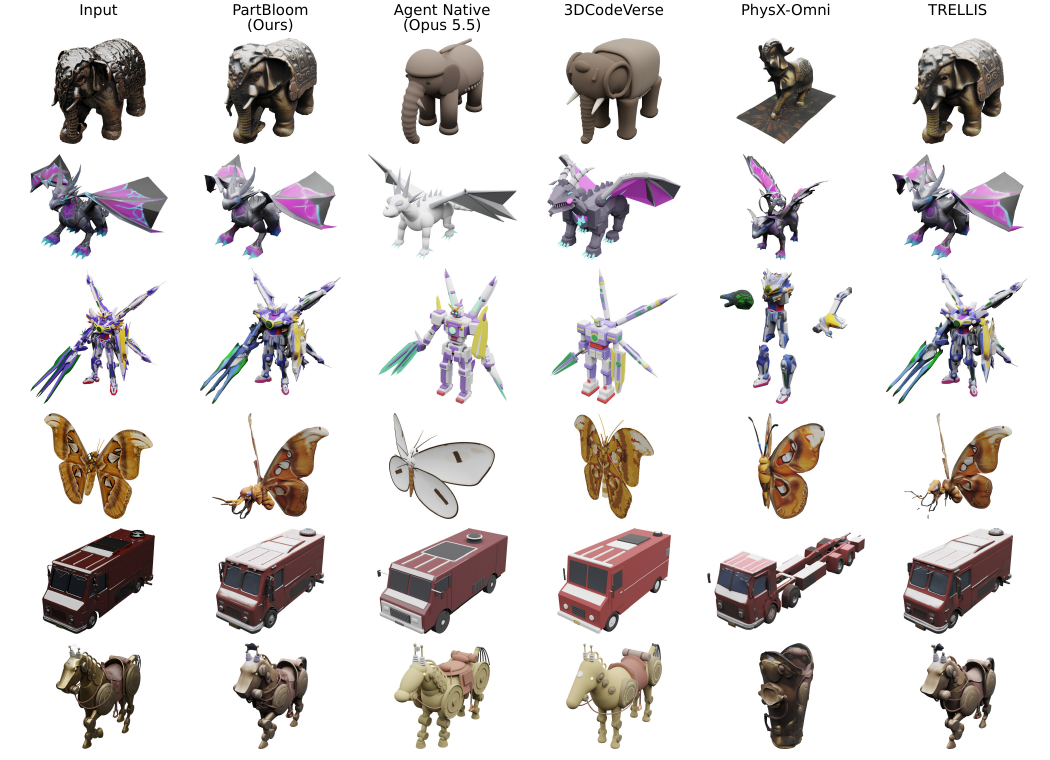}
  \vspace{-18pt}
  \caption{\textbf{Qualitative full-object generation} on six objects from \genbench.
  All outputs are shown as textured assemblies. Agent Native uses Opus~5.5, the same LLM as \ours.
  Outputs share camera and lighting settings.}
  \vspace{-16pt}
  \label{fig:gen_qualitative}
\end{figure*}

\subsection{Part-Aware Generation}
\label{sec:exp_part}

\paragraph{Datasets.}
We use 300 objects from two sources with part annotations. \emph{\tinybench} consists of the 200 objects of
PartObjaverse-Tiny~\cite{sampart3d}, with its renders as input images and its instance labels as ground-truth parts.
\emph{\physxbench} consists of 100 objects from the official test split of PartVerse~\cite{copart}, with ground-truth parts cut from
the face labels of the assembled mesh. Every object comes with one input image and the 2D masks of the parts visible in
that view.

\paragraph{Baselines.}
We compare with eleven methods of two kinds. \emph{Part-native generation} methods produce parts directly from the image:
PartCrafter~\cite{partcrafter}, PartPacker~\cite{partpacker}, FlexPart~\cite{flexpart} and OmniPart~\cite{omnipart}.
\emph{Whole-mesh segmentation and completion} methods decompose the same TRELLIS~\cite{trellis}
mesh generated from the input image: SAM3D-Part~\cite{sam3dpart}, HiToPS~\cite{hitops}, PartLLM~\cite{partllm},
SegviGen~\cite{segvigen}, Alchemy~\cite{alchemy}, and HoloPart~\cite{holopart} and X-Part~\cite{xpart} (both on
P3-SAM~\cite{p3sam} segments). Every method receives the strongest condition it supports
(\cref{tab:part}). FlexPart and PartCrafter support at
most 16 parts and fail on 22 and 29 objects, respectively, and HoloPart fails on 2; these objects are excluded from the
corresponding averages.

\paragraph{Metrics.}
Predicted and ground-truth part sets are each normalized so that the longest edge of the bounding box of the whole object
is 2. Since the methods output different canonical frames, we rigidly align the prediction to the ground truth: the
candidates are the result of mesh registration and ICP~\cite{icp} initialized from the 24 axis-aligned rotations, scored by the
Chamfer distance between the whole objects. Candidates within $(1+\varepsilon)$ of the best score, $\varepsilon=0.02$, are
treated as ties, which avoids penalizing symmetric objects for an arbitrary choice. The visible ground-truth parts are then
matched one-to-one to the predicted parts by the Hungarian algorithm~\cite{hungarian} on the part Chamfer distance, and for every matched
pair we compute the Chamfer distance (CD), the voxel IoU at pitch 0.03 (IoU$_v$), and the IoU of the axis-aligned
bounding boxes (IoU$_b$), following the part metrics of FlexPart~\cite{flexpart}. We average over matched pairs and then over objects, and report the tie candidate with the
lowest part CD.

\paragraph{Results.}
\Cref{tab:part} and \cref{fig:qualitative} compare part-aware generation. \ours achieves the best mean on all six
dataset--metric pairs. Relative to OmniPart, the strongest baseline, which receives the same part masks, it lowers part
CD by 34.5\% on \tinybench and 38.0\% on \physxbench, and does so on 131 of 200 and 61 of 100 objects.

\emph{The gain comes from the decomposition, not from a better overall shape.} The alignment score, the Chamfer distance
between the whole objects, measures the overall shape independently of how it is divided. On \physxbench, OmniPart
reconstructs the whole object slightly better than \ours (0.082 \vs 0.084), yet its part CD is 61\% higher. For \ours,
part CD is 1.39$\times$ (\tinybench) and 1.01$\times$ (\physxbench) the whole-object CD, compared with
1.99$\times$ and 1.68$\times$ for OmniPart and at least 2.0$\times$ for every segmentation-based method. The
segmentation-based methods confirm this from the other side: all of them divide a TRELLIS mesh of similar quality and
reach similar part CD (0.25--0.30 on \tinybench), and the methods that receive part masks hold no systematic advantage over
those that do not. Knowing which parts exist does not help once they are fused into one surface whose hidden and
contacting regions were never generated; \ours builds every part amodally before adding detail.

\emph{The gain grows with the number of parts.} On objects with at most three visible parts, \ours lowers part CD by
24\% relative to OmniPart; on the 29 objects with 16 or more parts, by 54\%, and does so on 25 of them. The part CD of \ours stays
between 0.10 and 0.12 across these groups, while that of OmniPart rises from 0.15 to 0.25. Planning and constructing parts
one by one thus scales to complex objects, where generating all parts jointly degrades.
The voxel IoU, which rewards surface agreement at a pitch of 0.03, is close per object (\ours is higher on 102 of 200
and 52 of 100 objects); the gains concentrate in CD and box IoU,
which depend on where each part is and how far it extends.


\subsection{Full-Object Generation}
\label{sec:exp_gen}

\paragraph{Dataset.}
We use 40 Toys4K~\cite{toys4k} objects with complex structure (\genbench): 25 animals, 7 robots, 5 vehicles and 3 other
objects. Each object is rendered once as the RGBA input image; rendering settings are given in
\suppref{sec:supp_render}. No method sees ground-truth geometry or other views.

\paragraph{Baselines.}
We compare with TRELLIS~\cite{trellis}, the monolithic generator that \ours builds on; PhysX-Omni~\cite{physxomni}, a
part-aware generator; \emph{Agent Native}, in which an LLM looks at the input image and writes a Blender Python program in
one pass, with up to two repairs for execution errors and no visual feedback, run with Claude Opus~5.5~\cite{claudeopus55}, GPT-6 Astra~\cite{gpt6astra} and
Gemini~4 Argon~\cite{gemini4argon}; and 3DCodeVerse~\cite{threedcodeverse}, an agentic code-based modeling system,
run with Claude Opus~5.5. All methods except PhysX-Omni receive the
RGBA image; PhysX-Omni receives it composited on black, as its official loader drops the alpha channel.

\paragraph{Metrics.}
Following TRELLIS.2~\cite{trellis2}, we measure consistency with the input image using CLIP-I and CLIP-N~\cite{clip},
ULIP-2-I~\cite{ulip2} and Uni3D-I~\cite{uni3d}, and a VLM judge (Qwen3.8-Max~\cite{qwen}) rates input fidelity, geometry
and appearance from 1 to 5; the protocol and the full table are given in \suppref{sec:supp_render}.

\paragraph{Results.}
\Cref{fig:gen_qualitative} compares textured assemblies from six examples.
\ours matches TRELLIS, the generator it refines with, on all automatic metrics and VLM ratings, and
the match holds per object rather than only on average: CLIP-I is higher on 21 objects and lower on 19, with a median
absolute difference of 0.8 points, and the VLM fidelity rating is identical on 30 of 40 objects. Building the structure
first is therefore neutral for image consistency, while \ours additionally outputs separate, closed parts.

The code-based agents fail in a different way. Their VLM geometry rating exceeds their fidelity rating by 0.68--0.85,
compared with 0.05 for \ours: they reproduce the coarse layout of an object but not its shape. The gap depends on the
object type. Their fidelity falls from 2.54--3.38 on the 13 mechanical objects (robots, vehicles and a mug) to
2.11--2.89 on the 27 organic ones, while \ours scores 4.00 and 3.78. Primitives assembled in code approximate mechanical
shapes far better than organic ones; \ours uses the agent only for the structure and leaves the surface to the generative prior.
Additional evaluation against ground-truth assets gives \ours the best mean CD, F-scores and multi-view LPIPS among the
seven methods; protocols, results and observed runtimes are given in \suppref{sec:supp_gt}.
In a blind ranking study over all 40 objects and six methods (\suppref{sec:supp_user_study}), evaluators rank \ours
first in 46\% of judgments, ahead of TRELLIS (28\%) despite the tie in automatic metrics; the VLM judge leans the same
way, rating the fidelity of \ours higher on 7 objects and lower on 3.


\subsection{Ablation Study}
\label{sec:exp_ablation}

We ablate each stage on 20-object subsets of \tinybench and \physxbench (Tiny and PartVerse below) and on \genbench, with a fixed seed and no
candidate selection; setups, tables and qualitative comparisons are in \suppref{sec:supp_ablation}.

\paragraph{Reference, Bloom and refinement.}
The F-scores at two thresholds separate what each stage contributes. Removing the shape reference causes the largest
loss: voxel IoU drops by 0.076 on Tiny and 0.133 on PartVerse, full-object CD nearly doubles, and the coarse F@5\% falls from
86.2 to 64.2. The error lies in the overall extent: a single image does not determine the depth of the object, which the
reference supplies. Removing Bloom has the opposite profile. F@5\% changes little (86.2 to 84.2), but F@1\% falls from
37.3 to 30.2 and CLIP-I from 87.3 to 79.6, so the constructed voxels already have the right coarse structure, and Bloom
adds the fine geometry and appearance. Skipping SS refinement raises CD on all three benchmarks while barely changing part
IoU: it improves the surface without moving part boundaries. Reviewer repair is targeted; it changes 19 of the 40
generation outputs and lowers CD on all three benchmarks.

\paragraph{Construction.}
Assigning the reference voxels to the Planner's boxes instead of building them (w/o Builder) is worse in CD and voxel
IoU on both part datasets and fails on 3/20 Tiny objects. In full-object generation it produces an output for 39 of the 40 objects; on these it copies the reference envelope and
achieves marginally better
whole-object metrics (\eg CD lower by 0.0012), but contains every planned part in only 36/40 objects; Full trades this small
envelope difference for complete, explicitly constructed parts.

\paragraph{Decoding.}
Per-part decoding raises part IoU slightly at equal CD but leaves seams: fused decoding
halves the gap between neighboring part surfaces (0.456 versus 0.965 coarse voxels) and reduces it on all 40 objects,
the better trade-off for assembled assets.

\section{Conclusion}
\label{sec:conclusion}

We presented \ours, which builds the part structure of an object explicitly before letting a generative 3D prior add
detail. An LLM agent plans semantic parts, constructs each of them with programmable voxel operations, and repairs the
result from rendered feedback; a part-preserving refinement of TRELLIS then turns the part-labeled voxels into detailed,
individually closed part meshes. On a 300-object part benchmark \ours achieves the lowest part Chamfer distance and
the highest part box IoU, and on full-object generation it matches its generative backbone in image consistency while
additionally delivering explicit parts.

Limitations, including agent cost, dependence on the shape reference and the resolution of the coarse grid, are
discussed in \suppref{sec:supp_limitations}.

\FloatBarrier   

\raggedbottom   
{
    \small
    \bibliographystyle{ieeenat_fullname}
    \bibliography{main}

@String(PAMI = {IEEE Trans. Pattern Anal. Mach. Intell.})

@String(CVPR= {IEEE Conf. Comput. Vis. Pattern Recog.})

@String(ICCV= {Int. Conf. Comput. Vis.})

@String(ECCV= {Eur. Conf. Comput. Vis.})

@String(NIPS= {Adv. Neural Inform. Process. Syst.})

@String(TOG= {ACM Trans. Graph.})

@String(ICLR = {Int. Conf. Learn. Represent.})

@String(PAMI  = {IEEE TPAMI})

@String(CVPR  = {CVPR})

@String(ICCV  = {ICCV})

@String(ECCV  = {ECCV})

@String(NIPS  = {NeurIPS})

@String(TOG   = {ACM TOG})

@String(ICLR  = {ICLR})

@inproceedings{trellis,
  title     = {Structured {3D} Latents for Scalable and Versatile {3D} Generation},
  author    = {Xiang, Jianfeng and Lv, Zelong and Xu, Sicheng and Deng, Yu and Wang, Ruicheng and Zhang, Bowen and Chen, Dong and Tong, Xin and Yang, Jiaolong},
  booktitle = CVPR,
  year      = {2025}
}

@article{trellis2,
  title   = {Native and Compact Structured Latents for {3D} Generation},
  author  = {Xiang, Jianfeng and Chen, Xiaoxue and Xu, Sicheng and Wang, Ruicheng and Lv, Zelong and Deng, Yu and Zhu, Hongyuan and Dong, Yue and Zhao, Hao and Yuan, Nicholas Jing and Yang, Jiaolong},
  journal = {arXiv preprint arXiv:2512.14692},
  year    = {2025}
}

@inproceedings{rectifiedflow,
  title     = {Flow Straight and Fast: Learning to Generate and Transfer Data with Rectified Flow},
  author    = {Liu, Xingchao and Gong, Chengyue and Liu, Qiang},
  booktitle = ICLR,
  year      = {2023}
}

@article{cfg,
  title   = {Classifier-Free Diffusion Guidance},
  author  = {Ho, Jonathan and Salimans, Tim},
  journal = {arXiv preprint arXiv:2207.12598},
  year    = {2022}
}

@inproceedings{sdedit,
  title     = {{SDEdit}: Guided Image Synthesis and Editing with Stochastic Differential Equations},
  author    = {Meng, Chenlin and He, Yutong and Song, Yang and Song, Jiaming and Wu, Jiajun and Zhu, Jun-Yan and Ermon, Stefano},
  booktitle = ICLR,
  year      = {2022}
}

@article{3dgs,
  title   = {{3D} {G}aussian Splatting for Real-Time Radiance Field Rendering},
  author  = {Kerbl, Bernhard and Kopanas, Georgios and Leimk{\"u}hler, Thomas and Drettakis, George},
  journal = TOG,
  volume  = {42},
  number  = {4},
  year    = {2023}
}

@inproceedings{clip,
  title     = {Learning Transferable Visual Models From Natural Language Supervision},
  author    = {Radford, Alec and Kim, Jong Wook and Hallacy, Chris and Ramesh, Aditya and Goh, Gabriel and Agarwal, Sandhini and Sastry, Girish and Askell, Amanda and Mishkin, Pamela and Clark, Jack and Krueger, Gretchen and Sutskever, Ilya},
  booktitle = {ICML},
  year      = {2021}
}

@inproceedings{ulip2,
  title     = {{ULIP-2}: Towards Scalable Multimodal Pre-training for {3D} Understanding},
  author    = {Xue, Le and Yu, Ning and Zhang, Shu and Panagopoulou, Artemis and Li, Junnan and Mart{\'\i}n-Mart{\'\i}n, Roberto and Wu, Jiajun and Xiong, Caiming and Xu, Ran and Niebles, Juan Carlos and Savarese, Silvio},
  booktitle = CVPR,
  year      = {2024}
}

@inproceedings{uni3d,
  title     = {{Uni3D}: Exploring Unified {3D} Representation at Scale},
  author    = {Zhou, Junsheng and Wang, Jinsheng and Ma, Baorui and Liu, Yu-Shen and Huang, Tiejun and Wang, Xinlong},
  booktitle = ICLR,
  year      = {2024}
}

@inproceedings{toys4k,
  title     = {Using Shape to Categorize: Low-Shot Learning with an Explicit Shape Bias},
  author    = {Stojanov, Stefan and Thai, Anh and Rehg, James M.},
  booktitle = CVPR,
  year      = {2021}
}

@article{sampart3d,
  title   = {{SAMPart3D}: Segment Any Part in {3D} Objects},
  author  = {Yang, Yunhan and Huang, Yukun and Guo, Yuan-Chen and Lu, Liangjun and Wu, Xiaoyang and Lam, Edmund Y. and Cao, Yan-Pei and Liu, Xihui},
  journal = {arXiv preprint arXiv:2411.07184},
  year    = {2024}
}

@article{hungarian,
  title   = {The {H}ungarian Method for the Assignment Problem},
  author  = {Kuhn, Harold W.},
  journal = {Naval Research Logistics Quarterly},
  volume  = {2},
  number  = {1--2},
  pages   = {83--97},
  year    = {1955}
}

@article{icp,
  title   = {A Method for Registration of {3-D} Shapes},
  author  = {Besl, Paul J. and McKay, Neil D.},
  journal = PAMI,
  volume  = {14},
  number  = {2},
  pages   = {239--256},
  year    = {1992}
}

@misc{blender,
  title        = {Blender -- a {3D} Modelling and Rendering Package},
  author       = {{Blender Online Community}},
  organization = {Blender Foundation},
  howpublished = {\url{https://www.blender.org}},
  year         = {2026}
}

@inproceedings{omnipart,
  title     = {{OmniPart}: Part-Aware {3D} Generation with Semantic Decoupling and Structural Cohesion},
  author    = {Yang, Yunhan and Zhou, Yufan and Guo, Yuan-Chen and Zou, Zi-Xin and Huang, Yukun and Liu, Ying-Tian and Xu, Hao and Liang, Ding and Cao, Yan-Pei and Liu, Xihui},
  booktitle = {SIGGRAPH Asia},
  year      = {2025}
}

@inproceedings{partcrafter,
  title     = {{PartCrafter}: Structured {3D} Mesh Generation via Compositional Latent Diffusion Transformers},
  author    = {Lin, Yuchen and Lin, Chenguo and Pan, Panwang and Yan, Honglei and Feng, Yiqiang and Mu, Yadong and Fragkiadaki, Katerina},
  booktitle = NIPS,
  year      = {2025}
}

@inproceedings{partpacker,
  title     = {Efficient Part-level {3D} Object Generation via Dual Volume Packing},
  author    = {Tang, Jiaxiang and Lu, Ruijie and Li, Zhaoshuo and Hao, Zekun and Li, Xuan and Wei, Fangyin and Song, Shuran and Zeng, Gang and Liu, Ming-Yu and Lin, Tsung-Yi},
  booktitle = NIPS,
  year      = {2025}
}

@inproceedings{flexpart,
  title     = {A Unified Framework for Image-to-{3D} Part Generation via Variable Granularity},
  author    = {Gu, Qiwen and Zhou, Xin and Chen, Xiwu and Zhu, Zhongyang and Zhang, Zhuo and Zhao, Junqiao},
  booktitle = NIPS,
  year      = {2026}
}

@article{physxomni,
  title   = {{PhysX-Omni}: Unified Simulation-Ready Physical {3D} Generation for Rigid, Deformable, and Articulated Objects},
  author  = {Cao, Ziang and Liu, Yinghao and Li, Haitian and Yao, Runmao and Hong, Fangzhou and Chen, Zhaoxi and Pan, Liang and Liu, Ziwei},
  journal = {arXiv preprint arXiv:2605.21572},
  year    = {2026}
}

@inproceedings{holopart,
  title     = {{HoloPart}: Generative {3D} Part Amodal Segmentation},
  author    = {Yang, Yunhan and Guo, Yuan-Chen and Huang, Yukun and Zou, Zi-Xin and Yu, Zhipeng and Li, Yangguang and Cao, Yan-Pei and Liu, Xihui},
  booktitle = ICLR,
  year      = {2026}
}

@article{xpart,
  title   = {{X-Part}: High Fidelity and Structure Coherent Shape Decomposition},
  author  = {Yan, Xinhao and Xu, Jiachen and Li, Yang and Ma, Changfeng and Yang, Yunhan and Wang, Chunshi and Zhao, Zibo and Lai, Zeqiang and Zhao, Yunfei and Chen, Zhuo and Guo, Chunchao},
  journal = {arXiv preprint arXiv:2509.08643},
  year    = {2025}
}

@article{p3sam,
  title   = {{P3-SAM}: Native {3D} Part Segmentation},
  author  = {Ma, Changfeng and Li, Yang and Yan, Xinhao and Xu, Jiachen and Yang, Yunhan and Wang, Chunshi and Zhao, Zibo and Guo, Yanwen and Chen, Zhuo and Guo, Chunchao},
  journal = {arXiv preprint arXiv:2509.06784},
  year    = {2025}
}

@article{hitops,
  title   = {{Hi-TOPS}: Hierarchical Topology-aware Scoring Prior for {3D} Part Decomposition},
  author  = {Wu, Ruoyu and Sun, Zhenhong and Gong, Xiaoming and Xian, Yuxin and Wang, Zhi and Chen, Yawen and Mo, Huadong and Dong, Daoyi},
  journal = {arXiv preprint arXiv:2608.00767},
  year    = {2026}
}

@inproceedings{sam3dpart,
  title     = {{SAM3D-Part}: Interactive Part Selection and Generation from {3D} Objects},
  author    = {Chang, Jiahao and Du, Dong and Sun, Wanhu and Zheng, Yujian and Pan, Chuanyu and Zhao, Bowen and Ye, Chongjie and Hu, Yuanming and Han, Xiaoguang},
  booktitle = {SIGGRAPH Asia},
  year      = {2026}
}

@article{alchemy,
  title   = {Scaling Versatile {3D} Assets Editing with a Million-Scale Dataset},
  author  = {Li, Badi and Huang, Tianxin and Zhou, Yu and Zheng, Wei-Shi and Ma, Yi and Gao, Shenghua},
  journal = {arXiv preprint arXiv:2609.34271},
  year    = {2026}
}

@article{segvigen,
  title   = {{SegviGen}: Repurposing {3D} Generative Model for Part Segmentation},
  author  = {Li, Lin and Feng, Haoran and Huang, Zehuan and Chen, Haohua and Nie, Wenbo and Hou, Shaohua and Fan, Keqing and Hu, Pan and Wang, Sheng and Li, Buyu and Sheng, Lu},
  journal = {arXiv preprint arXiv:2603.16869},
  year    = {2026}
}

@article{partllm,
  title   = {{PartLLM}: A Unified Multimodal Foundation for {3D} Part Segmentation},
  author  = {Zhu, Zhe and Zhang, Yiheng and Li, Peng and Zhao, Zixing and Chen, Honghua and Zhang, Yaqing and Wan, Le and Dou, Zhiyang and Lin, Cheng and Liu, Yuan and Wei, Mingqiang and Wang, Wenping},
  journal = TOG,
  note    = {SIGGRAPH Asia},
  year    = {2026}
}

@article{threedcodeverse,
  title   = {{3DCodeVerse}: Exploring {3D} Worlds as Code},
  author  = {Gao, Yipeng and Zeng, Ziyao and Huang, Jinfa and Li, Yijiang and Xiong, Haolin and Qin, Wang and Yu, Xinlei and Yao, Youheng and Zhang, Jie and Lin, Kun-Yu and Liu, Rong and Zhao, Yinyuan and Zhao, Yajie and Guo, Meiqi and Luo, Jiebo and Shu, Lei and Ge, Yunhao and Hu, Xinyu and Itti, Laurent},
  journal = {arXiv preprint arXiv:2610.22341},
  year    = {2026}
}

@misc{claudeopus55,
  title        = {Introducing {Claude Opus 5.5}},
  author       = {{Anthropic}},
  howpublished = {\url{https://www.anthropic.com/news/claude-opus-5-5}},
  year         = {2026}
}

@misc{gpt6astra,
  title        = {{GPT-6 Astra}},
  author       = {{OpenAI}},
  howpublished = {\url{https://openai.com/index/gpt-6-astra/}},
  year         = {2026}
}

@misc{gemini4argon,
  title        = {{Gemini 4 Argon}: Our Next Era of Frontier Intelligence},
  author       = {{Google DeepMind}},
  howpublished = {\url{https://blog.google/intl/en-in/products/gemini-4-argon-our-next-era-of-frontier-intelligence/}},
  year         = {2026}
}

@misc{qwen,
  title        = {{Qwen3.8-Max}},
  author       = {{Qwen Team}},
  howpublished = {\url{https://www.alibabagroup.com/document-2021044032125272064}},
  year         = {2026}
}

@inproceedings{lpips,
  title={The Unreasonable Effectiveness of Deep Features as a Perceptual Metric},
  author={Zhang, Richard and Isola, Phillip and Efros, Alexei A. and Shechtman, Eli and Wang, Oliver},
  booktitle={Proceedings of the IEEE Conference on Computer Vision and Pattern Recognition},
  pages={586--595},
  year={2018}
}

@inproceedings{xcube,
  title = {{XCube}: Large-Scale {3D} Generative Modeling using Sparse Voxel Hierarchies},
  author = {Ren, Xuanchi and Huang, Jiahui and Zeng, Xiaohui and Museth, Ken and Fidler, Sanja and Williams, Francis},
  booktitle = CVPR,
  pages = {4209--4219},
  year = {2024},
  url = {https://openaccess.thecvf.com/content/CVPR2024/html/Ren_XCube_Large-Scale_3D_Generative_Modeling_using_Sparse_Voxel_Hierarchies_CVPR_2024_paper.html}
}

@inproceedings{copart,
  title = {From One to More: Contextual Part Latents for {3D} Generation},
  author = {Dong, Shaocong and Ding, Lihe and Chen, Xiao and Li, Yaokun and Wang, Yuxin and Wang, Yucheng and Wang, Qi and Kim, Jaehyeok and Gao, Chenjian and Huang, Zhanpeng and Wang, Zibin and Xue, Tianfan and Xu, Dan},
  booktitle = ICCV,
  year = {2025},
  url = {https://arxiv.org/abs/2507.08772}
}

@inproceedings{blenderalchemy,
  title = {{BlenderAlchemy}: Editing {3D} Graphics with Vision-Language Models},
  author = {Huang, Ian and Yang, Guandao and Guibas, Leonidas},
  booktitle = ECCV,
  year = {2024},
  url = {https://arxiv.org/abs/2404.17672}
}

@article{blenderllm,
  title = {{BlenderLLM}: Training Large Language Models for Computer-Aided Design with Self-improvement},
  author = {Du, Yuhao and Chen, Shunian and Zan, Wenbo and Li, Peizhao and Wang, Mingxuan and Song, Dingjie and Li, Bo and Hu, Yan and Wang, Benyou},
  journal = {arXiv preprint arXiv:2412.14203},
  year = {2024},
  url = {https://arxiv.org/abs/2412.14203}
}

@article{clay,
  title = {{CLAY}: A Controllable Large-scale Generative Model for Creating High-quality {3D} Assets},
  author = {Zhang, Longwen and Wang, Ziyu and Zhang, Qixuan and Qiu, Qiwei and Pang, Anqi and Jiang, Haoran and Yang, Wei and Xu, Lan and Yu, Jingyi},
  journal = {arXiv preprint arXiv:2406.13897},
  year = {2024},
  url = {https://arxiv.org/abs/2406.13897}
}

@article{hunyuan3d21,
  title = {{Hunyuan3D 2.1}: From Images to High-Fidelity {3D} Assets with Production-Ready {PBR} Material},
  author = {{Tencent Hunyuan3D Team}},
  journal = {arXiv preprint arXiv:2506.15442},
  year = {2025},
  url = {https://arxiv.org/abs/2506.15442}
}

@article{ultrashape,
  title = {{UltraShape 1.0}: High-Fidelity {3D} Shape Generation via Scalable Geometric Refinement},
  author = {Jia, Tanghui and Yan, Dongyu and Hao, Dehao and Li, Yang and Zhang, Kaiyi and He, Xianyi and Li, Lanjiong and Wang, Yuhan and Chen, Jinnan and Jiang, Lutao and Yin, Qishen and Quan, Long and Chen, Ying-Cong and Yuan, Li},
  journal = {arXiv preprint arXiv:2512.21185},
  year = {2025},
  url = {https://arxiv.org/abs/2512.21185}
}

@article{codeworldmodel,
  title = {Code World Model: Coding Agent as World Brain},
  author = {Chen, Yiwen and Lin, Guosheng and Zhang, Chi},
  journal = {arXiv preprint arXiv:2608.25927},
  year = {2026},
  url = {https://arxiv.org/abs/2608.25927}
}

@misc{codevideomodel,
  title = {Code Video Model},
  author = {Liang, Zhiyang and Zhang, Jiawei and Qian, Guocheng and Chen, Dongdong and Wan, Ziyu},
  year = {2026},
  month = oct,
  note = {Preprint},
  doi = {10.13140/RG.2.2.34014.80961},
  url = {https://code-video-model.github.io/tech_report.pdf}
}

@misc{mundo,
  title = {{Mundo}: Customized World Model},
  author = {Luo, Yihang and Xu, Zunnan and Zhou, Shangchen and Lan, Yushi and Liao, Kang and Gong, Zerui and Wu, Xiaoming and Tao, Qingyi and Wu, Zhonghua and Jin, Bixuan and Wang, Fei and Hou, Zhi and Wang, Xiaogang and Pan, Xingang and Loy, Chen Change},
  year = {2026},
  url = {https://mundo-world-model.github.io/}
}

@article{cocodeworld,
  title = {{CoCode-World}: Shared {3D} Proxy Representation for Multi-Player World Models},
  author = {Li, Qirui and Zhang, Xin and Chen, Yabo and Hao, Jinkun and Rosin, Paul L. and Lai, Yu-Kun and Huang, Haibin and Chen, Yin and Yi, Ran and Zhang, Chi},
  journal = {arXiv preprint arXiv:2611.15602},
  year = {2026},
  url = {https://arxiv.org/abs/2611.15602}
}

@article{bwmforge,
  title = {{BWM-Forge}: Agentic World Programming for Embodied Intelligence},
  author = {{BWM Team}},
  journal = {arXiv preprint arXiv:2611.16221},
  year = {2026},
  url = {https://arxiv.org/abs/2611.16221}
}

@article{idea23d,
 title={{Idea23D: Collaborative LMM Agents Enable 3D Model Generation from Interleaved Multimodal Inputs}},
 author={Chen, Junhao and Li, Xiang and Ye, Xiaojun and Li, Chao and Fan, Zhaoxin and Zhao, Hao},
 year={2024},
 journal={arXiv preprint arXiv:2404.04363},
 url={https://arxiv.org/abs/2404.04363}
}

@article{procedura,
 title={{Procedura: Agentic 3D Modeling with Procedural Control}},
 author={Lin, Youtian and Yang, Yikang and Hu, Zhanpeng and Zhou, Mengqi and Zhang, Feihu and Cao, Xun and Liu, Jiaheng and Yao, Yao},
 year={2026},
 journal={arXiv preprint arXiv:2608.26238},
 url={https://arxiv.org/abs/2608.26238}
}

@article{octfusion,
 title={{OctFusion: Octree-based Diffusion Models for 3D Shape Generation}},
 author={Xiong, Bojun and Wei, Si-Tong and Zheng, Xin-Yang and Cao, Yan-Pei and Lian, Zhouhui and Wang, Peng-Shuai},
 year={2024},
 journal={arXiv preprint arXiv:2408.14732},
 url={https://arxiv.org/abs/2408.14732}
}

@article{direct3ds2,
 title={{Direct3D-S2: Gigascale 3D Generation Made Easy with Spatial Sparse Attention}},
 author={Wu, Shuang and Lin, Youtian and Zhang, Feihu and Zeng, Yifei and Yang, Yikang and Bao, Yajie and Qian, Jiachen and Zhu, Siyu and Cao, Xun and Torr, Philip and Yao, Yao},
 year={2025},
 journal={arXiv preprint arXiv:2505.17412},
 url={https://arxiv.org/abs/2505.17412}
}

@article{sparc3d,
 title={{Sparc3D: Sparse Representation and Construction for High-Resolution 3D Shapes Modeling}},
 author={Li, Zhihao and Wang, Yufei and Zheng, Heliang and Luo, Yihao and Wen, Bihan},
 year={2025},
 journal={arXiv preprint arXiv:2505.14521},
 url={https://arxiv.org/abs/2505.14521}
}

@article{ultra3d,
 title={{Ultra3D: Efficient and High-Fidelity 3D Generation with Part Attention}},
 author={Chen, Yiwen and Li, Zhihao and Wang, Yikai and Zhang, Hu and Li, Qin and Zhang, Chi and Lin, Guosheng},
 year={2025},
 journal={arXiv preprint arXiv:2507.17745},
 url={https://arxiv.org/abs/2507.17745}
}

@misc{hi3d,
 title={{Hi3D v1.0}},
 author={{Hi3D Team}},
 year={2026},
 url={https://huggingface.co/hi3d-official/Hi3Dv1.0}
}

@misc{gpt56sol,
 title={{GPT-5.6 and GPT-6 Pro in ChatGPT}},
 author={{OpenAI}},
 year={2026},
 url={https://help.openai.com/en/articles/20001354-gpt-56-in-chatgpt/}
}

@inproceedings{hi3dgen,
  author    = {Ye, Chongjie and Wu, Yushuang and Lu, Ziteng and Chang, Jiahao
               and Guo, Xiaoyang and Zhou, Jiaqing and Zhao, Hao and Han, Xiaoguang},
  title     = {{Hi3DGen}: High-fidelity {3D} Geometry Generation from Images
               via Normal Bridging},
  booktitle = {Proceedings of the IEEE/CVF International Conference on Computer Vision (ICCV)},
  year      = {2025},
  month     = oct,
  pages     = {25050--25061}
}

@misc{weng2026feedforward3deditinglearns,
      title={{Feedforward 3D Editing Learns from Semantic-Part Transformation}}, 
      author={Jiawei Weng and Saining Zhang and Zhenxin Diao and Peishuo Li and Henghaofan Zhang and Junhao Chen and Hao Zhao},
      year={2026},
      eprint={2605.27351},
      archivePrefix={arXiv},
      primaryClass={cs.CV},
      url={https://arxiv.org/abs/2605.27351}, 
}

@misc{li2025voxhammertrainingfreeprecisecoherent,
      title={{VoxHammer: Training-Free Precise and Coherent 3D Editing in Native 3D Space}}, 
      author={Lin Li and Zehuan Huang and Haoran Feng and Gengxiong Zhuang and Rui Chen and Chunchao Guo and Lu Sheng},
      year={2025},
      eprint={2508.19247},
      archivePrefix={arXiv},
      primaryClass={cs.CV},
      url={https://arxiv.org/abs/2508.19247}, 
}

@misc{chi2026vinedresser3dagentictextguided3d,
      title={{Vinedresser3D: Agentic Text-guided 3D Editing}}, 
      author={Yankuan Chi and Xiang Li and Zixuan Huang and James M. Rehg},
      year={2026},
      eprint={2602.19542},
      archivePrefix={arXiv},
      primaryClass={cs.CV},
      url={https://arxiv.org/abs/2602.19542}, 
}

@misc{wang2024gaussianeditorediting3dgaussians,
      title={{GaussianEditor: Editing 3D Gaussians Delicately with Text Instructions}}, 
      author={Junjie Wang and Jiemin Fang and Xiaopeng Zhang and Lingxi Xie and Qi Tian},
      year={2024},
      eprint={2311.16037},
      archivePrefix={arXiv},
      primaryClass={cs.CV},
      url={https://arxiv.org/abs/2311.16037}, 
}

@misc{zhang2025modelrigalldiverse,
      title={{One Model to Rig Them All: Diverse Skeleton Rigging with UniRig}}, 
      author={Jia-Peng Zhang and Cheng-Feng Pu and Meng-Hao Guo and Yan-Pei Cao and Shi-Min Hu},
      year={2025},
      eprint={2504.12451},
      archivePrefix={arXiv},
      primaryClass={cs.GR},
      url={https://arxiv.org/abs/2504.12451}, 
}

@misc{xu2020rignetneuralriggingarticulated,
      title={{RigNet: Neural Rigging for Articulated Characters}}, 
      author={Zhan Xu and Yang Zhou and Evangelos Kalogerakis and Chris Landreth and Karan Singh},
      year={2020},
      eprint={2005.00559},
      archivePrefix={arXiv},
      primaryClass={cs.GR},
      url={https://arxiv.org/abs/2005.00559}, 
}

@misc{song2025puppeteerriganimate3d,
      title={{Puppeteer: Rig and Animate Your 3D Models}}, 
      author={Chaoyue Song and Xiu Li and Fan Yang and Zhongcong Xu and Jiacheng Wei and Fayao Liu and Jiashi Feng and Guosheng Lin and Jianfeng Zhang},
      year={2025},
      eprint={2508.10898},
      archivePrefix={arXiv},
      primaryClass={cs.CV},
      url={https://arxiv.org/abs/2508.10898}, 
}

@misc{gong2026mocapanythingunified3dmotion,
      title={{MoCapAnything: Unified 3D Motion Capture for Arbitrary Skeletons from Monocular Videos}}, 
      author={Kehong Gong and Zhengyu Wen and Weixia He and Mingxi Xu and Qi Wang and Ning Zhang and Zhengyu Li and Dongze Lian and Wei Zhao and Xiaoyu He and Mingyuan Zhang},
      year={2026},
      eprint={2512.10881},
      archivePrefix={arXiv},
      primaryClass={cs.CV},
      url={https://arxiv.org/abs/2512.10881}, 
}

@misc{chen2026videomodelsnative4d,
      title={{Video Models as Native 4D Renderers: World-Grounded Conditioning from Animated Mesh}}, 
      author={Junhao Chen and Mingjin Chen and Henghaofan Zhang and Minglin Chen and Liaoyuan Fan and Boran Zhang and Saining Zhang and Mingze Sun and Hao Zhao and Ruqi Huang and Zhihao Li and Yufei Wang},
      year={2026},
      eprint={2608.00094},
      archivePrefix={arXiv},
      primaryClass={cs.CV},
      url={https://arxiv.org/abs/2608.00094}, 
}

@misc{lyu2026rfwaagenticproceduralgeneration,
      title={{RFW-A: Agentic Procedural Generation of 400K Articulated Assets over 500 Categories}}, 
      author={Yuanbo Lyu and Changjian Pan and Saining Zhang and Yi Yang and Peishuo Li and Zhiheng Li and Jialu Liu and Junhao Chen and Jiawei Weng and Yupeng Gao and Weiqing Xiao and Wenyi Li and Jiarui Guo and Rui Zhang and Jingrun Du and Weiyi Lin and Zenan Meng and Hu Wei and Lin Qu and Zongzheng Zhang and Hao Zhao and Chaojian Li},
      year={2026},
      eprint={2610.40333},
      archivePrefix={arXiv},
      primaryClass={cs.CV},
      url={https://arxiv.org/abs/2610.40333}, 
}

@misc{shen2026gaussianartunifiedmodelinggeometry,
      title={{GaussianArt: Unified Modeling of Geometry and Motion for Articulated Objects}}, 
      author={Licheng Shen and Saining Zhang and Honghan Li and Peilin Yang and Zihao Huang and Zongzheng Zhang and Hao Zhao},
      year={2026},
      eprint={2508.14891},
      archivePrefix={arXiv},
      primaryClass={cs.CV},
      url={https://arxiv.org/abs/2508.14891}, 
}

@misc{huang2026arthoiarticulatedhumanobjectinteraction,
      title={{ArtHOI: Articulated Human-Object Interaction Synthesis by 4D Reconstruction from Video Priors}}, 
      author={Zihao Huang and Tianqi Liu and Zhaoxi Chen and Shaocong Xu and Saining Zhang and Lixing Xiao and Zhiguo Cao and Wei Li and Hao Zhao and Ziwei Liu},
      year={2026},
      eprint={2603.04338},
      archivePrefix={arXiv},
      primaryClass={cs.CV},
      url={https://arxiv.org/abs/2603.04338}, 
}

@misc{guo2026rfwseverydaydeformableobjects,
      title={{RFW-S: Everyday Deformable Objects with Independent Simulation Verification}}, 
      author={Jiarui Guo and Saining Zhang and Jiaying Wan and Jiawei Weng and Junhao Chen and Rui Zhang and Yuanbo Lyu and Zhiheng Lee and Peishuo Li and Jingrun Du and Weiqing Xiao and Weiyi Lin and Zenan Meng and Hu Wei and Lin Qu and Zongzheng Zhang and Hao Zhao and Chaojian Li},
      year={2026},
      eprint={2611.23056},
      archivePrefix={arXiv},
      primaryClass={cs.RO},
      url={https://arxiv.org/abs/2611.23056}, 
}

@misc{weng2026rfwwscalingphysicalasset,
      title={{RFW-W: Scaling Physical Asset Universes for Generative Embodied Simulation}}, 
      author={Jiawei Weng and Rui Zhang and Saining Zhang and Changjian Pan and Yuanbo Lyu and Jiarui Guo and Yongzhi Li and Guolin Liu and Jialu Liu and Jiankun Wang and Yi Yang and Peishuo Li and Zhiheng Li and Jiaying Wan and Junhao Chen and Weiqing Xiao and Jingrun Du and Wenyi Li and Weiyi Lin and Zenan Meng and Hu Wei and Lin Qu and Zongzheng Zhang and Hao Zhao and Chaojian Li},
      year={2026},
      eprint={2611.33013},
      archivePrefix={arXiv},
      primaryClass={cs.CV},
      url={https://arxiv.org/abs/2611.33013}, 
}

@misc{cao2025physxanythingsimulationreadyphysical3d,
      title={{PhysX-Anything: Simulation-Ready Physical 3D Assets from Single Image}}, 
      author={Ziang Cao and Fangzhou Hong and Zhaoxi Chen and Liang Pan and Ziwei Liu},
      year={2025},
      eprint={2511.13648},
      archivePrefix={arXiv},
      primaryClass={cs.CV},
      url={https://arxiv.org/abs/2511.13648}, 
}

@misc{cao2025physx3dphysicalgrounded3dasset,
      title={{PhysX-3D: Physical-Grounded 3D Asset Generation}}, 
      author={Ziang Cao and Zhaoxi Chen and Liang Pan and Ziwei Liu},
      year={2025},
      eprint={2507.12465},
      archivePrefix={arXiv},
      primaryClass={cs.CV},
      url={https://arxiv.org/abs/2507.12465}, 
}

@misc{zhou2026articraftagenticscalablearticulated,
      title={{Articraft: An Agentic System for Scalable Articulated 3D Asset Generation}}, 
      author={Matt Zhou and Ruining Li and Xiaoyang Lyu and Zhaomou Song and Zhening Huang and Chuanxia Zheng and Christian Rupprecht and Andrea Vedaldi and Shangzhe Wu},
      year={2026},
      eprint={2605.15187},
      archivePrefix={arXiv},
      primaryClass={cs.CV},
      url={https://arxiv.org/abs/2605.15187}, 
}

@misc{chen2024urdformerpipelineconstructingarticulated,
      title={{URDFormer: A Pipeline for Constructing Articulated Simulation Environments from Real-World Images}}, 
      author={Zoey Chen and Aaron Walsman and Marius Memmel and Kaichun Mo and Alex Fang and Karthikeya Vemuri and Alan Wu and Dieter Fox and Abhishek Gupta},
      year={2024},
      eprint={2405.11656},
      archivePrefix={arXiv},
      primaryClass={cs.RO},
      url={https://arxiv.org/abs/2405.11656}, 
}

@misc{ye2025gsocc3dscalingvisiononlyoccupancy,
      title={{GS-Occ3D: Scaling Vision-only Occupancy Reconstruction with Gaussian Splatting}}, 
      author={Baijun Ye and Minghui Qin and Saining Zhang and Moonjun Gong and Shaoting Zhu and Zebang Shen and Luan Zhang and Lu Zhang and Hao Zhao and Hang Zhao},
      year={2025},
      eprint={2507.19451},
      archivePrefix={arXiv},
      primaryClass={cs.CV},
      url={https://arxiv.org/abs/2507.19451}, 
}

@misc{xu2025cruisecooperativereconstructionediting,
      title={{CRUISE: Cooperative Reconstruction and Editing in V2X Scenarios using Gaussian Splatting}}, 
      author={Haoran Xu and Saining Zhang and Peishuo Li and Baijun Ye and Xiaoxue Chen and Huan-ang Gao and Jv Zheng and Xiaowei Song and Ziqiao Peng and Run Miao and Jinrang Jia and Yifeng Shi and Guangqi Yi and Hang Zhao and Hao Tang and Hongyang Li and Kaicheng Yu and Hao Zhao},
      year={2025},
      eprint={2507.18473},
      archivePrefix={arXiv},
      primaryClass={cs.CV},
      url={https://arxiv.org/abs/2507.18473}, 
}

@inproceedings{shuai2026gennav,
  title={{{Gen-NAV}: Generative Simulation with Gaussian Photorealistic Rendering for Evolving Environments}},
  author={Shuai, Yinghao and Zhang, Saining and Jiang, Zijian and Chen, Yuantao and Zhao, Hao},
  booktitle={IROS}, year={2026}, url={https://ieeexplore.ieee.org/document/11777428}
}

@article{li2026genncap,
  title={{{Gen-NCAP}: A Generative Simulator for Corner Case Benchmarking in End-to-End Autonomous Driving}},
  author={Gen Li and Nan Wang and Yunlong Li and Ziyang Yan and Yinghao Shuai and Saining Zhang and Shu Han and Shaocong Xu and Baijun Ye and Lu Zhang and Luan Zhang and Paul Barsch and Zebang Shen and Chaojian Li and Hang Zhao and Ya-Qin Zhang and Hao Zhao},
  journal={Proceedings of the IASEAI Conference}, volume={2}, number={1}, pages={369--381}, year={2026}, url={https://ojs.aaai.org/index.php/IASEAI/article/view/43038}
}

@misc{chen2026enginenativeeditable3dworld,
      title={{Engine-Native Editable 3D World Reconstruction with Objects and Lighting}}, 
      author={Junhao Chen and Xinghao Chen and Henghaofan Zhang and Zihao Qiao and Saining Zhang and Yongzhi Li and Ruqi Huang and Sisi Li and Yimin Sheng and Jianyi Zhu and Hao Zhao},
      year={2026},
      eprint={2607.20889},
      archivePrefix={arXiv},
      primaryClass={cs.CV},
      url={https://arxiv.org/abs/2607.20889}, 
}

@misc{chen2026videoworldturningmonocular,
      title={{One Video, One World: Turning Monocular Video into Physical 4D Scenes}}, 
      author={Junhao Chen and Boran Zhang and Mingjin Chen and Henghaofan Zhang and Saining Zhang and Congcong Zhu and Hao Zhao and Ruqi Huang and Zhihao Li and Yufei Wang},
      year={2026},
      eprint={2606.31388},
      archivePrefix={arXiv},
      primaryClass={cs.CV},
      url={https://arxiv.org/abs/2606.31388}, 
}

@misc{xia2026sagescalableagentic3d,
      title={{SAGE: Scalable Agentic 3D Scene Generation for Embodied AI}}, 
      author={Hongchi Xia and Xuan Li and Zhaoshuo Li and Qianli Ma and Jiashu Xu and Ming-Yu Liu and Yin Cui and Tsung-Yi Lin and Wei-Chiu Ma and Shenlong Wang and Shuran Song and Fangyin Wei},
      year={2026},
      eprint={2602.10116},
      archivePrefix={arXiv},
      primaryClass={cs.CV},
      url={https://arxiv.org/abs/2602.10116}, 
}

@misc{pfaff2026scenesmithagenticgenerationsimulationready,
      title={{SceneSmith: Agentic Generation of Simulation-Ready Indoor Scenes}}, 
      author={Nicholas Pfaff and Thomas Cohn and Sergey Zakharov and Rick Cory and Russ Tedrake},
      year={2026},
      eprint={2602.09153},
      archivePrefix={arXiv},
      primaryClass={cs.RO},
      url={https://arxiv.org/abs/2602.09153}, 
}

@misc{he2026neoworldproprogramminginteractivescenes,
      title={{NeoWorld-Pro: Programming Interactive Scenes from Monocular Images for Embodied Simulation}}, 
      author={Yumeng He and Eachen Soong and Xiaotian Yang and Weijia Zhang and Zanwei Zhou and Junru Gong and Xiaokang Yang and Yunbo Wang},
      year={2026},
      eprint={2608.24212},
      archivePrefix={arXiv},
      primaryClass={cs.CV},
      url={https://arxiv.org/abs/2608.24212}, 
}

@misc{wang2026unifyingappearancecodesbilateral,
      title={{Unifying Appearance Codes and Bilateral Grids for Driving Scene Gaussian Splatting}}, 
      author={Nan Wang and Yuantao Chen and Lixing Xiao and Weiqing Xiao and Bohan Li and Zhaoxi Chen and Chongjie Ye and Shaocong Xu and Saining Zhang and Ziyang Yan and Pierre Merriaux and Lei Lei and Tianfan Xue and Hao Zhao},
      year={2026},
      eprint={2506.05280},
      archivePrefix={arXiv},
      primaryClass={cs.CV},
      url={https://arxiv.org/abs/2506.05280}, 
}

@misc{zhang2024droneassistedroadgaussiansplatting,
      title={{Drone-assisted Road Gaussian Splatting with Cross-view Uncertainty}}, 
      author={Saining Zhang and Baijun Ye and Xiaoxue Chen and Yuantao Chen and Zongzheng Zhang and Cheng Peng and Yongliang Shi and Hao Zhao},
      year={2024},
      eprint={2408.15242},
      archivePrefix={arXiv},
      primaryClass={cs.CV},
      url={https://arxiv.org/abs/2408.15242}, 
}

@misc{zhang2026dexoraopensourcevlahighdof,
      title={{Dexora: Open-source VLA for High-DoF Bimanual Dexterity}}, 
      author={Zongzheng Zhang and Jingrui Pang and Zhuo Yang and Kun Li and Minwen Liao and Saining Zhang and Guoxuan Chi and Jinbang Guo and Huan-ang Gao and Modi Shi and Dongyun Ge and Yao Mu and Jiayuan Gu and Rui Chen and Hao Dong and Huazhe Xu and Li Yi and Yixin Zhu and Hang Zhao and Pengwei Wang and Shanghang Zhang and Guocai Yao and Jianyu Chen and Hongyang Li and Hao Zhao},
      year={2026},
      eprint={2605.18722},
      archivePrefix={arXiv},
      primaryClass={cs.RO},
      url={https://arxiv.org/abs/2605.18722}, 
}

@misc{liu2025lightxgenerative4dvideo,
      title={{Light-X: Generative 4D Video Rendering with Camera and Illumination Control}}, 
      author={Tianqi Liu and Zhaoxi Chen and Zihao Huang and Shaocong Xu and Saining Zhang and Chongjie Ye and Bohan Li and Zhiguo Cao and Wei Li and Hao Zhao and Ziwei Liu},
      year={2025},
      eprint={2512.05115},
      archivePrefix={arXiv},
      primaryClass={cs.CV},
      url={https://arxiv.org/abs/2512.05115}, 
}

@misc{cui2026liberosafetycomprehensivebenchmarkphysical,
      title={{LIBERO-Safety: A Comprehensive Benchmark for Physical and Semantic Safety in Vision-Language-Action Models}}, 
      author={Rongxu Cui and Zongzheng Zhang and Jingrui Pang and Haohan Chi and Jinbang Guo and Saining Zhang and Shaoxuan Xie and Xin Jin and Yao Mu and Jiaolong Yang and Guocai Yao and Xianyuan Zhan and Ya-Qin Zhang and Hao Zhao},
      year={2026},
      eprint={2606.23686},
      archivePrefix={arXiv},
      primaryClass={cs.RO},
      url={https://arxiv.org/abs/2606.23686}, 
}

@misc{xu2025diffusionknowstransparencyrepurposing,
      title={{Diffusion Knows Transparency: Repurposing Video Diffusion for Transparent Object Depth and Normal Estimation}}, 
      author={Shaocong Xu and Songlin Wei and Qizhe Wei and Zheng Geng and Hong Li and Licheng Shen and Qianpu Sun and Shu Han and Bin Ma and Bohan Li and Chongjie Ye and Yuhang Zheng and Nan Wang and Saining Zhang and Hao Zhao},
      year={2025},
      eprint={2512.23705},
      archivePrefix={arXiv},
      primaryClass={cs.CV},
      url={https://arxiv.org/abs/2512.23705}, 
}

@misc{xiao2026controllableradarsimulationwaveform,
      title={{Controllable Radar Simulation with Waveform Parameter Embedding}}, 
      author={Weiqing Xiao and Hao Huang and Chonghao Zhong and Yujie Lin and Nan Wang and Xiaoxue Chen and Zhaoxi Chen and Saining Zhang and Shuocheng Yang and Pierre Merriaux and Lei Lei and Hao Zhao},
      year={2026},
      eprint={2506.03134},
      archivePrefix={arXiv},
      primaryClass={eess.SP},
      url={https://arxiv.org/abs/2506.03134}, 
}

@misc{zhang2026plugandplaytrafficelementawareness,
      title={{Plug-and-Play Traffic Element Awareness for End-to-End Autonomous Driving}}, 
      author={Zongzheng Zhang and Jijun Wang and Saining Zhang and Shuo Wang and Yiru Wang and Hai Yang and Yang Chen and Yuwen Heng and Hao Sun and Anqing Jiang and Hao Zhao},
      year={2026},
      eprint={2608.18035},
      archivePrefix={arXiv},
      primaryClass={cs.CV},
      url={https://arxiv.org/abs/2608.18035}, 
}

@misc{yang2026orv4doccupancycentricrobot,
      title={{ORV: 4D Occupancy-centric Robot Video Generation}}, 
      author={Xiuyu Yang and Bohan Li and Shaocong Xu and Nan Wang and Chongjie Ye and Zhaoxi Chen and Minghan Qin and Yikang Ding and Zheng Zhu and Xin Jin and Hang Zhao and Hao Zhao},
      year={2026},
      eprint={2506.03079},
      archivePrefix={arXiv},
      primaryClass={cs.CV},
      url={https://arxiv.org/abs/2506.03079}, 
}

@misc{li2025unisceneunifiedoccupancycentricdriving,
      title={{UniScene: Unified Occupancy-centric Driving Scene Generation}}, 
      author={Bohan Li and Jiazhe Guo and Hongsi Liu and Yingshuang Zou and Yikang Ding and Xiwu Chen and Hu Zhu and Feiyang Tan and Chi Zhang and Tiancai Wang and Shuchang Zhou and Li Zhang and Xiaojuan Qi and Hao Zhao and Mu Yang and Wenjun Zeng and Xin Jin},
      year={2025},
      eprint={2412.05435},
      archivePrefix={arXiv},
      primaryClass={cs.CV},
      url={https://arxiv.org/abs/2412.05435}, 
}

@misc{chen2025robotwin20scalabledata,
      title={{RoboTwin 2.0: A Scalable Data Generator and Benchmark with Strong Domain Randomization for Robust Bimanual Robotic Manipulation}}, 
      author={Tianxing Chen and Zanxin Chen and Baijun Chen and Zijian Cai and Yibin Liu and Zixuan Li and Qiwei Liang and Xianliang Lin and Yiheng Ge and Zhenyu Gu and Weiliang Deng and Yubin Guo and Tian Nian and Xuanbing Xie and Qiangyu Chen and Kailun Su and Tianling Xu and Guodong Liu and Mengkang Hu and Huan-ang Gao and Kaixuan Wang and Zhixuan Liang and Yusen Qin and Xiaokang Yang and Ping Luo and Yao Mu},
      year={2025},
      eprint={2506.18088},
      archivePrefix={arXiv},
      primaryClass={cs.RO},
      url={https://arxiv.org/abs/2506.18088}, 
}

@misc{chen2026robodojounifiedsimandrealbenchmark,
      title={{RoboDojo: A Unified Sim-and-Real Benchmark for Comprehensive Evaluation of Generalist Robot Manipulation Policies}}, 
      author={Tianxing Chen and Yue Chen and Zixuan Li and Junyuan Tang and Kailun Su and Haoran Lu and Weijie Wan and Baijun Chen and Songling Liu and Haowen Yan and Honghao Su and Zhiyang Dou and Kaixuan Wang and Dandan Zhang and Yunze Liu and Yan Qin and Qiwei Liang and Qiwei Wu and Zijian Lin and Wenwei Lin and Yuran Wang and Minghua He and Tianshu Wu and Ruihai Wu and Jingquan Zhou and Kai-Chong Lei and Haibao Yu and Yuanfeng Ji and Weiyang Jin and Guanyu Lin and Xiaofan Li and Qi Xiong and Renjing Xu and Zhongyu Li and Wenhao Chai and Enze Xie and Ziwei Wang and Yao Mu and Hao Dong and Wojciech Matusik and Mingyu Ding and Wenbo Ding and Ping Luo and Masayoshi Tomizuka},
      year={2026},
      eprint={2607.04434},
      archivePrefix={arXiv},
      primaryClass={cs.RO},
      url={https://arxiv.org/abs/2607.04434}, 
}

@misc{liu2026robouniverse10kscalingeraagentic,
      title={{RoboUniverse-10K: Toward the Scaling Era of Agentic Robotics via Real-to-Sim Environments}}, 
      author={Jinkun Liu and Yingze Wang and Situ Wang and Deyao Hong and Mingju Gao and Wenyi Li and Yizhe Chi and Youjie Zheng and Kaisen Yang and Xiangyang Wang and Bingxiang He and Yuxin Zuo and Boyuan Chen and Yue Chen and Cheng Qian and Tianxing Chen and Huichi Zhou and Huaxiu Yao and Hao Tang and Hao Zhou and Ya-Qin Zhang and Calvin Xiao and Tiga Altman and Huan-ang Gao},
      year={2026},
      eprint={2611.31002},
      archivePrefix={arXiv},
      primaryClass={cs.RO},
      url={https://arxiv.org/abs/2611.31002}, 
}

@misc{liu2023liberobenchmarkingknowledgetransfer,
      title={{LIBERO: Benchmarking Knowledge Transfer for Lifelong Robot Learning}}, 
      author={Bo Liu and Yifeng Zhu and Chongkai Gao and Yihao Feng and Qiang Liu and Yuke Zhu and Peter Stone},
      year={2023},
      eprint={2306.03310},
      archivePrefix={arXiv},
      primaryClass={cs.AI},
      url={https://arxiv.org/abs/2306.03310}, 
}

@misc{ranawaka2026simfoundrymodularautomatedscene,
      title={{SimFoundry: Modular and Automated Scene Generation for Policy Learning and Evaluation}}, 
      author={Nadun Ranawaka and Josiah Wong and Wei-Lin Pai and Wei-Teng Chu and Tianyuan Dai and Masoud Moghani and Hang Yin and Yunfan Jiang and Wesley Durbano and Brandon Huynh and Yu Fang and Danfei Xu and Ruohan Zhang and Li Fei-Fei and Linxi Fan and Bowen Wen and Ajay Mandlekar and Yuke Zhu},
      year={2026},
      eprint={2606.28276},
      archivePrefix={arXiv},
      primaryClass={cs.RO},
      url={https://arxiv.org/abs/2606.28276}, 
}

@misc{wu2023marsinstanceawaremodularrealistic,
      title={{MARS: An Instance-aware, Modular and Realistic Simulator for Autonomous Driving}}, 
      author={Zirui Wu and Tianyu Liu and Liyi Luo and Zhide Zhong and Jianteng Chen and Hongmin Xiao and Chao Hou and Haozhe Lou and Yuantao Chen and Runyi Yang and Yuxin Huang and Xiaoyu Ye and Zike Yan and Yongliang Shi and Yiyi Liao and Hao Zhao},
      year={2023},
      eprint={2307.15058},
      archivePrefix={arXiv},
      primaryClass={cs.CV},
      doi={https://doi.org/10.1007/978-981-99-8850-1_1},
      url={https://arxiv.org/abs/2307.15058}, 
}

@misc{yang2024drivearenaclosedloopgenerativesimulation,
      title={{DriveArena: A Closed-loop Generative Simulation Platform for Autonomous Driving}}, 
      author={Xuemeng Yang and Licheng Wen and Yukai Ma and Jianbiao Mei and Xin Li and Tiantian Wei and Wenjie Lei and Daocheng Fu and Pinlong Cai and Min Dou and Botian Shi and Liang He and Yong Liu and Yu Qiao},
      year={2024},
      eprint={2408.00415},
      archivePrefix={arXiv},
      primaryClass={cs.RO},
      url={https://arxiv.org/abs/2408.00415}, 
}

@misc{xia2024video2gamerealtimeinteractiverealistic,
      title={{Video2Game: Real-time, Interactive, Realistic and Browser-Compatible Environment from a Single Video}}, 
      author={Hongchi Xia and Zhi-Hao Lin and Wei-Chiu Ma and Shenlong Wang},
      year={2024},
      eprint={2404.09833},
      archivePrefix={arXiv},
      primaryClass={cs.CV},
      url={https://arxiv.org/abs/2404.09833}, 
}

@misc{bruce2024geniegenerativeinteractiveenvironments,
      title={{Genie: Generative Interactive Environments}}, 
      author={Jake Bruce and Michael Dennis and Ashley Edwards and Jack Parker-Holder and Yuge Shi and Edward Hughes and Matthew Lai and Aditi Mavalankar and Richie Steigerwald and Chris Apps and Yusuf Aytar and Sarah Bechtle and Feryal Behbahani and Stephanie Chan and Nicolas Heess and Lucy Gonzalez and Simon Osindero and Sherjil Ozair and Scott Reed and Jingwei Zhang and Konrad Zolna and Jeff Clune and Nando de Freitas and Satinder Singh and Tim Rocktäschel},
      year={2024},
      eprint={2402.15391},
      archivePrefix={arXiv},
      primaryClass={cs.LG},
      url={https://arxiv.org/abs/2402.15391}, 
}

@misc{he2026matrixgame20opensourcerealtime,
      title={{Matrix-game 2.0: An open-source, real-time, and streaming interactive world model}}, 
      author={Xianglong He and Chunli Peng and Zexiang Liu and Boyang Wang and Yifan Zhang and Qi Cui and Fei Kang and Biao Jiang and Mengyin An and Yangyang Ren and Baixin Xu and Hao-Xiang Guo and Kaixiong Gong and Size Wu and Wei Li and Xuchen Song and Yang Liu and Yangguang Li and Yahui Zhou},
      year={2026},
      eprint={2508.13009},
      archivePrefix={arXiv},
      primaryClass={cs.CV},
      url={https://arxiv.org/abs/2508.13009}, 
}

@misc{gui2026worldsmithunifiedagentic3d,
      title={WorldSmith: Unified Agentic 3D and 4D Content Creation}, 
      author={Ke Gui and Ru Zhang and Saining Zhang and Weibin Yun and Henghaofan Zhang and Junhao Chen and Yuanbo Lyu and Peilin Yang and Jiarui Guo and Jiawei Weng and Hao Zhao and Huimin Lu},
      year={2026},
      eprint={2611.38609},
      archivePrefix={arXiv},
      primaryClass={cs.CV},
      url={https://arxiv.org/abs/2611.38609}, 
}
}

\clearpage
\setcounter{page}{1}
\renewcommand{\thepage}{S\arabic{page}}
\maketitlesupplementary
\appendix

\section{Full-Object Evaluation Settings}
\label{sec:supp_render}

\paragraph{Input images.}
Each \genbench object is rendered once with the Cycles renderer of Blender~\cite{blender} as an RGBA image of
$1024\times1024$ pixels, from azimuth $35^\circ$ and elevation $25^\circ$ with a field of view of $40^\circ$.

\paragraph{Evaluation views.}
The automatic metrics of \cref{sec:exp_gen} use four views at azimuth $0^\circ$, $90^\circ$, $180^\circ$ and $270^\circ$,
elevation $30^\circ$, with $512\times512$ pixels.

\paragraph{Metrics.}
Following TRELLIS.2~\cite{trellis2}, we measure consistency with the input image. Every output is rendered from these four views
under shared lighting, with every material set to metallic 0 and roughness 1 so that exporter defaults do not affect color. CLIP-I and CLIP-N are the
CLIP~\cite{clip} ViT-L/14 similarities between the input image and the textured and normal renders, respectively.
ULIP-2-I~\cite{ulip2} and Uni3D-I~\cite{uni3d} are the similarities between the input image and a 10k-point colored
point cloud sampled from the surface of the output. All four are averaged over objects and multiplied by 100. In addition,
a VLM judge (Qwen3.8-Max~\cite{qwen}) sees the input image together with the anonymous RGB and normal renders and
rates input fidelity, geometry and appearance from 1 to 5.

\begin{table*}[t]
\centering
\caption{\textbf{Full-object generation} on \genbench (40 objects). CLIP, ULIP-2 and Uni3D scores are input-image similarities
($\times 100$); VLM scores are ratings from 1 to 5 by Qwen3.8-Max. Higher is better for all metrics. Best in \textbf{bold}, second \underline{underlined}.}
\vspace{-8pt}
\label{tab:gen}
\setlength{\tabcolsep}{5.3pt}
\begin{tabular}{lccccccc}
\toprule
Method & CLIP-I & CLIP-N & ULIP-2-I & Uni3D-I & Fidelity & Geometry & Appearance \\
\midrule
TRELLIS~\cite{trellis} & \underline{87.43} & \underline{76.44} & \textbf{48.92} & \underline{40.96} & \underline{3.75} & \underline{3.88} & \underline{3.80} \\
PhysX-Omni~\cite{physxomni} & 80.09 & 71.86 & 37.90 & 31.09 & 2.18 & 2.33 & 2.78 \\
Agent Native (Opus 5.5) & 80.91 & 73.95 & 42.14 & 38.32 & 2.70 & 3.55 & 3.40 \\
Agent Native (GPT-6 Astra) & 80.38 & 73.49 & 43.22 & 38.99 & 2.75 & 3.50 & 3.55 \\
Agent Native (Gemini 4 Argon) & 78.14 & 73.74 & 39.08 & 35.11 & 2.25 & 2.93 & 2.75 \\
3DCodeVerse~\cite{threedcodeverse} (Opus 5.5) & 81.47 & 74.30 & 43.20 & 38.66 & 3.05 & 3.78 & 3.73 \\
\midrule
\textbf{PartBloom (Opus 5.5)} & \textbf{87.44} & \textbf{76.68} & \underline{48.78} & \textbf{41.06} & \textbf{3.85} & \textbf{3.90} & \textbf{3.83} \\
\bottomrule
\end{tabular}
\vspace{-10pt}
\end{table*}

\section{Full-Object Fidelity to Ground Truth}
\label{sec:supp_gt}

\paragraph{Scope.}
We evaluate the same 40 objects and seven methods as in \cref{sec:exp_gen}.
These measurements complement input-image consistency with fidelity to the reference asset.
We evaluate on Toys4K-40, a fixed 40-object subset of Toys4K stratified by category and part count.
Single-view input leaves unseen surfaces ambiguous, so agreement with one ground-truth asset
is not a complete measure of generation quality.

\paragraph{Geometry protocol.}
We evaluate the assembled mesh, without part matching or a Boolean union;
all triangle surfaces, including internal and overlapping surfaces, contribute to sampling.
We apply scene-node transforms, convert glTF coordinates to Blender coordinates,
center each complete mesh at its axis-aligned bounding-box center, and normalize its longest side to one.
We retain the native orientation, without ICP or selection among rotations.
We independently sample 100,000 points by triangle surface area from each mesh
(seed 1 for generated meshes and seed 2 for ground truth); the same ground-truth samples
are shared by all methods for an object.
For generated points $P$ and reference points $Q$, we compute
\begin{equation}
\mathrm{CD}(P,Q)=
\frac{1}{|P|}\sum_{p\in P}\min_{q\in Q}\|p-q\|_2+
\frac{1}{|Q|}\sum_{q\in Q}\min_{p\in P}\|q-p\|_2.
\end{equation}
Distances are unsquared, and the two directional means are summed.
F-score is the harmonic mean of precision and recall based on nearest-neighbor distances
at thresholds 0.01 and 0.05, corresponding to 1\% and 5\% of the normalized longest side.

\paragraph{Rendered fidelity.}
We compute LPIPS~\cite{lpips} with the AlexNet backbone and version 0.1 weights.
For each object, the reference is rendered from its original Blender file using the same
four cameras, lighting, World, and material standardization as the generated outputs
(\cref{sec:supp_render}). Images use $512\times512$ pixels, Cycles with 128 samples and RGB
denoising, Filmic color management, metallic 0, and roughness 1.
We composite RGBA on black and map RGB to $[-1,1]$ before LPIPS inference, with no image alignment.
Camera matrices and rendering settings are checked across each pair, and existing generated
renders are reused only after checking model identity and image hashes.
We average the four view scores within each object, then average over objects.
LPIPS reflects joint differences in shape, pose, and appearance, rather than texture alone.

\begin{table*}[t]
\centering
\caption{\textbf{Fidelity to ground-truth assets} on \genbench. Each method covers all 40 objects;
LPIPS uses 160 paired views per method. F-scores are percentages. Best means are in \textbf{bold}.
All results use fixed native poses without ICP or rotation selection.}
\label{tab:supp_gt}
\begin{tabular}{lrrrr}
\toprule
Method & CD $\downarrow$ & F@1\% $\uparrow$ & F@5\% $\uparrow$ & LPIPS $\downarrow$ \\
\midrule
TRELLIS & 0.07205 & 35.01 & 81.01 & 0.18732 \\
PhysX-Omni & 0.17938 & 10.99 & 42.01 & 0.31165 \\
Agent Native (Opus 5.5) & 0.09039 & 23.55 & 69.62 & 0.24151 \\
Agent Native (GPT-6 Astra) & 0.08422 & 23.35 & 69.07 & 0.25181 \\
Agent Native (Gemini 4 Argon) & 0.08926 & 23.54 & 67.53 & 0.24705 \\
3DCodeVerse (Opus 5.5) & 0.10832 & 21.96 & 64.69 & 0.24498 \\
\midrule
\textbf{PartBloom (Opus 5.5)} & \textbf{0.05850} & \textbf{38.49} & \textbf{86.80} & \textbf{0.17017} \\
\bottomrule
\end{tabular}
\end{table*}

\paragraph{Results.}
\ours achieves the best mean in all four metrics in \cref{tab:supp_gt}.
Relative to TRELLIS, it lowers the mean CD by 0.0136 and LPIPS by 0.0172, and raises F@1\% and F@5\% by
3.5 and 5.8 points. These means describe the selected 40 objects.

\section{User Study}
\label{sec:supp_user_study}

\begin{figure}[t]
\centering
\includegraphics[width=\linewidth]{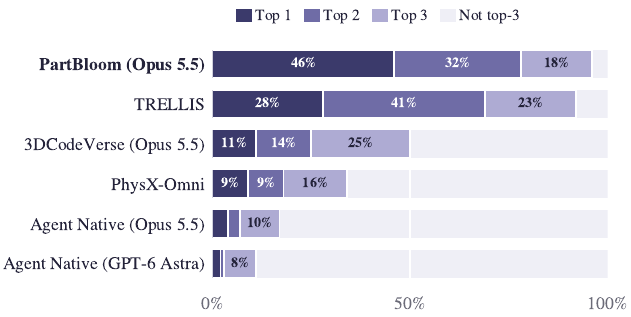}
\caption{\textbf{User study} on \genbench (40 objects): share of judgments ranking each method first, second or
third among six anonymous results (textured turntables).}
\label{fig:user_study}
\end{figure}

We conduct a blind ranking study on all 40 objects with six methods: \ours, 3DCodeVerse, TRELLIS, Agent Native
(Opus~5.5 and GPT-6 Astra) and PhysX-Omni. For each object, evaluators see the input image and six
synchronized turntables with anonymous method identities in randomized order,
and select the best three results in order, judging geometry, appearance, input fidelity and visible artifacts on
textured renders. Part decomposition is not evaluated.
We recruited 30 participants, all non-expert university students. Each participant evaluated 20 of the 40 objects,
yielding 600 rankings in total.
As shown in \cref{fig:user_study}, \ours is ranked first in 46\% of judgments, ahead of TRELLIS (28\%) despite their
comparable automatic metrics, and is among the top three in 96\%. The code-based and part-aware baselines are rarely
preferred: 3DCodeVerse is ranked first in 11\% and PhysX-Omni in 9\% of judgments.

\section{Observed Runtime}
\label{sec:supp_runtime}

We report recorded per-object wall times for PhysX-Omni, 3DCodeVerse, and \ours in
\cref{tab:supp_runtime}. Each row contains 40 timing observations.
Both mean and median are reported because long runs can substantially affect the mean.
The records have different timing boundaries: \ours includes final export and post-export
preview rendering in standard batch runs; PhysX-Omni mixes loading-inclusive and resident
runs; and 3DCodeVerse records the outer agent process, including API waiting, tool execution,
and verification. These are descriptive measurements of recorded runs, not a controlled
warm-start speed benchmark or the cumulative cost of all candidate searches and revisions.
We therefore do not infer a speedup factor from this table.

\begin{table}[t]
\centering
\caption{\textbf{Observed runtime} in minutes per object. Each method has 40 observations.
Timing boundaries differ as described in the text; no best result is highlighted.}
\label{tab:supp_runtime}
\begin{tabular}{lrr}
\toprule
Method & Mean (min) & Median (min) \\
\midrule
PhysX-Omni & 18.54 & 11.55 \\
3DCodeVerse (Opus 5.5) & 18.98 & 8.67 \\
PartBloom (Opus 5.5) & 11.94 & 10.83 \\
\bottomrule
\end{tabular}
\end{table}

\section{Agent Settings and Execution Budgets}
\label{sec:supp_agent_settings}

\paragraph{Main benchmark configuration.}
The canonical \ours configuration in the main comparison tables uses Claude Opus~5.5
with high reasoning effort for planning, decomposition audit, construction, visual review,
and candidate selection. The Builder has a limit of 10 requests per part and 20 requests
per repair round, with at most two repair rounds. Decomposition audit is allowed up to
two rounds where enabled. Bloom uses noise time $t_0=0.65$ and 12 refinement steps.
The main benchmark configuration produces three refinement candidates and uses the
Reviewer to select one; the shape reference uses seed~1.

\paragraph{Controlled component ablations.}
Both tasks use fixed refinement seed~1 and no candidate selector in the component
ablations. Generation uses image-driven, input-evidence construction and review
instructions with medium reasoning effort. The part task uses mask-conditioned
planning and construction instructions with high reasoning effort. Full uses refinement
seed~1 in both tasks. Removing SS refinement preserves SLat sampling and fused mesh
decoding. The coarse-voxel reference exports the cell surfaces directly.

\paragraph{Additional part-benchmark configuration.}
\Cref{tab:supp_agent_part_settings} reports two Opus~5.5
configurations on the full 300-object part benchmark. The high-effort configuration is
the canonical Full result used in the main comparison. The medium-effort configuration
is reported as an additional configuration.

\begin{table}[t]
\centering
\caption{\textbf{Opus~5.5 configuration results.} Full-benchmark
measurements with visible GT part masks. The canonical Full configuration uses high
reasoning effort; the additional configuration uses medium effort. Part CD is unscaled.
}
\label{tab:supp_agent_part_settings}
\footnotesize
\setlength{\tabcolsep}{2.4pt}
\begin{tabular}{lrrrrrr}
\toprule
\multirow{2}{*}{Effort} & \multicolumn{3}{c}{\tinybench (200)} & \multicolumn{3}{c}{\physxbench (100)} \\
\cmidrule(lr){2-4} \cmidrule(lr){5-7}
 & Part CD$\downarrow$ & IoU$_v\uparrow$ & IoU$_b\uparrow$
 & Part CD$\downarrow$ & IoU$_v\uparrow$ & IoU$_b\uparrow$ \\
\midrule
Medium & 0.1466 & 0.2510 & 0.4109 & 0.1200 & 0.3192 & 0.4731 \\
Full (high) & 0.1233 & 0.2758 & 0.4438 & 0.0850 & 0.3558 & 0.5292 \\
\bottomrule
\end{tabular}
\end{table}

\paragraph{Other agents and the VLM evaluator.}
Agent Native uses high reasoning effort for each evaluated model: Claude Opus~5.5,
GPT-6 Astra, and Gemini~4 Argon. It permits up to two repairs of execution errors and
receives no rendered visual feedback. The 3DCodeVerse results use Claude Opus~5.5.
Qwen3.8-Max uses
medium reasoning effort for the auxiliary anonymous-render evaluation.

\section{Complete Ablations}
\label{sec:supp_ablation}

\paragraph{Setup.}
Part ablations use fixed 20-object subsets of \tinybench and \physxbench, stratified by category and part
count; generation ablations use the 40 objects of
\genbench. The quantitative runs use SS/SLat seed~1 without candidate selection, and generation geometry follows
\cref{sec:supp_gt}.

\paragraph{Variants.}
Each variant changes one stage of Full.
\begin{itemize}
  \item \emph{w/o shape reference} removes the reference renders, the voxel target and the reference operations. The
  input image and, on the part task, the input part masks remain.
  \item \emph{w/o Builder} replaces the Builder and the Reviewer: every reference voxel is assigned to a
  Planner box (children, then smaller boxes, take priority; uncovered voxels go to the nearest box), without
  connectivity cleanup. It produces an output for 17/20 Tiny, 20/20 PartVerse and 39/40 generation objects, and is compared
  with Full on these objects.
  \item \emph{w/o Reviewer repair} keeps the first Builder result.
  \item \emph{w/o SS refinement} skips sparse-structure refinement and keeps SLat generation and fused decoding.
  \item \emph{w/o Bloom} exports the coarse voxel surfaces directly, skipping SS, SLat and learned decoding.
  \item \emph{Per-part decoding} decodes every part on its own, from the same latent, support and labels.
\end{itemize}

\begin{table*}[t]
\centering
\small
\caption{\textbf{Complete part-aware generation ablations} on 20-object subsets of \tinybench and \physxbench. The lower block compares Full and w/o Builder on the objects where the latter succeeds (17 Tiny, 20 PartVerse). Best in bold.}
\label{tab:supp_ablation_part}
\setlength{\tabcolsep}{5pt}
\begin{tabular}{lrrrrrr}
\toprule
 & \multicolumn{6}{c}{Part-aware generation} \\
\cmidrule(lr){2-7}
 & \multicolumn{3}{c}{Tiny (20)} & \multicolumn{3}{c}{PartVerse (20)} \\
\cmidrule(lr){2-4}\cmidrule(lr){5-7}
Variant & CD $\downarrow$ & IoU$_v$ $\uparrow$ & IoU$_b$ $\uparrow$ & CD $\downarrow$ & IoU$_v$ $\uparrow$ & IoU$_b$ $\uparrow$ \\
\midrule
\textbf{Full} & \textbf{0.1864} & 0.2238 & 0.3777 & 0.0852 & 0.3652 & 0.5584 \\
w/o shape reference & 0.2467 & 0.1480 & 0.3150 & 0.1796 & 0.2326 & 0.4126 \\
w/o Reviewer repair & 0.1892 & 0.2259 & 0.3790 & 0.0872 & 0.3599 & 0.5586 \\
w/o SS refinement & 0.2068 & 0.2264 & 0.3864 & 0.0905 & 0.3609 & 0.5610 \\
w/o Bloom & 0.1903 & 0.1938 & 0.3745 & 0.0962 & 0.3007 & 0.5417 \\
Per-part decoding & 0.1864 & \textbf{0.2322} & \textbf{0.3867} & \textbf{0.0847} & \textbf{0.3741} & \textbf{0.5699} \\
\midrule
\textbf{Full} (matched) & \textbf{0.1343} & \textbf{0.2363} & \textbf{0.4030} & \textbf{0.0852} & \textbf{0.3652} & \textbf{0.5584} \\
w/o Builder & 0.1670 & 0.2052 & 0.3609 & 0.1237 & 0.3159 & 0.5027 \\
\bottomrule
\end{tabular}
\end{table*}

\begin{table*}[t]
\centering
\small
\caption{\textbf{Complete full-object generation ablations} on \genbench. Similarities and F-scores $\times$100. The lower block compares Full and w/o Builder on the 39 objects where the latter produces an output. Best in bold.}
\label{tab:supp_ablation_gen}
\setlength{\tabcolsep}{4pt}
\begin{tabular}{lrrrrrrr}
\toprule
Variant & CLIP-I $\uparrow$ & CLIP-N $\uparrow$ & ULIP-2-I $\uparrow$ & Uni3D-I $\uparrow$ & CD $\downarrow$ & F@1\% $\uparrow$ & F@5\% $\uparrow$ \\
\midrule
\textbf{Full} & \textbf{87.268} & 76.421 & 48.352 & 40.443 & \textbf{0.05935} & 37.261 & \textbf{86.182} \\
w/o shape reference & 86.158 & 75.699 & 47.408 & 39.590 & 0.11045 & 20.409 & 64.212 \\
w/o Reviewer repair & 87.141 & \textbf{76.562} & \textbf{48.372} & 40.196 & 0.06022 & 37.113 & 85.801 \\
w/o SS refinement & 86.772 & 76.079 & 47.968 & 40.351 & 0.06102 & 36.222 & 85.420 \\
w/o Bloom & 79.587 & 68.300 & 36.910 & 36.167 & 0.06329 & 30.238 & 84.237 \\
Per-part decoding & 86.909 & 76.430 & 48.256 & \textbf{40.489} & 0.05947 & \textbf{37.267} & 86.147 \\
\midrule
\textbf{Full} (matched) & \textbf{87.381} & 76.343 & 48.456 & 40.584 & 0.05311 & 38.102 & 87.875 \\
w/o Builder & 87.351 & \textbf{76.423} & \textbf{48.936} & \textbf{40.990} & \textbf{0.05191} & \textbf{39.639} & \textbf{88.317} \\
\bottomrule
\end{tabular}
\end{table*}

\begin{table}[!t]
\centering
\small
\caption{\textbf{Construction and decoding.} w/o Builder assigns the reference voxels to the Planner's boxes; both of its rows use the objects where it succeeds. Sep.\ is the gap between neighboring part surfaces on \genbench, in coarse voxels.}
\label{tab:ablation_construction_decode}
\setlength{\tabcolsep}{3.3pt}
\begin{tabular*}{\linewidth}{@{\extracolsep{\fill}}lrrrr@{}}
\toprule
 & \multicolumn{4}{c}{Part-aware generation} \\
\cmidrule(lr){2-5}
 & \multicolumn{2}{c}{Tiny (17)} & \multicolumn{2}{c}{PartVerse (20)} \\
\cmidrule(lr){2-3}\cmidrule(lr){4-5}
Construction & CD $\downarrow$ & IoU$_v$ $\uparrow$ & CD $\downarrow$ & IoU$_v$ $\uparrow$ \\
\midrule
w/o Builder & 0.1670 & 0.2052 & 0.1237 & 0.3159 \\
\textbf{Full} & \textbf{0.1343} & \textbf{0.2363} & \textbf{0.0852} & \textbf{0.3652} \\
\midrule
 & \multicolumn{3}{c}{Part-aware (Tiny+PartVerse)} & Full-object \\
\cmidrule(lr){2-4}\cmidrule(lr){5-5}
Decoding & CD $\downarrow$ & IoU$_v$ $\uparrow$ & IoU$_b$ $\uparrow$ & Sep. $\downarrow$ \\
\midrule
Per-part & 0.1356 & \textbf{0.3032} & \textbf{0.4783} & 0.965 \\
Fused (\textbf{Full}) & 0.1358 & 0.2945 & 0.4680 & \textbf{0.456} \\
\bottomrule
\end{tabular*}
\end{table}

\begin{figure*}[p]
  \centering
  \captionsetup{skip=4pt}
  \includegraphics[width=\textwidth,height=0.965\textheight,keepaspectratio]{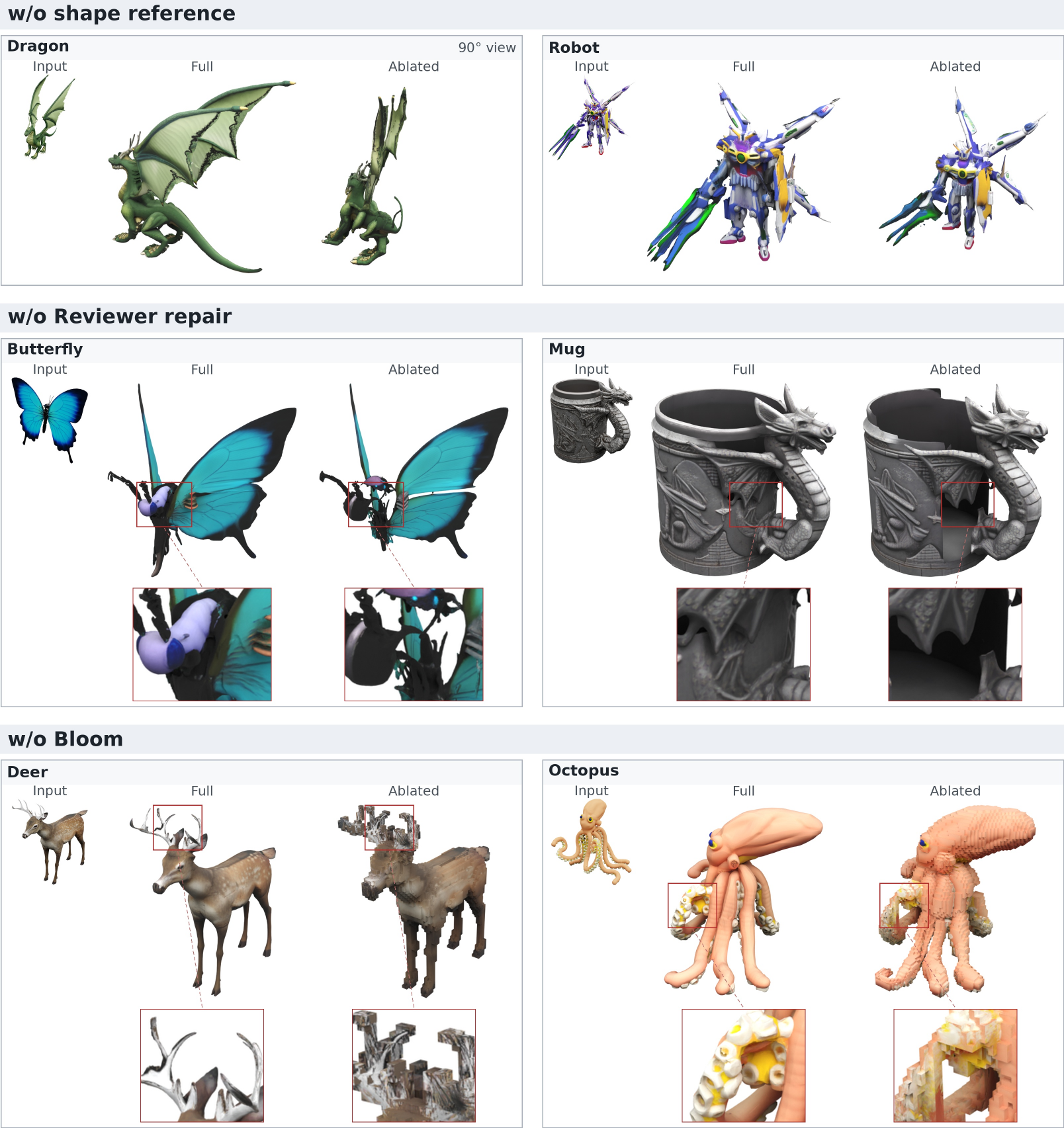}
  \caption{\textbf{Full-object generation ablations (1/2).}}
  \label{fig:supp_abl_gen}
\end{figure*}

\paragraph{Shape reference and Bloom.}
Both are essential. Removing either one worsens almost every metric on both tasks. Without the shape reference the
agent loses the extent of the object along the viewing direction: shapes swell, shrink or collapse, and parts merge
(\cref{fig:supp_abl_part1}, \cref{fig:supp_abl_gen}). Without Bloom,
CLIP-I falls from 87.3 to 79.6 and part voxel IoU drops on both datasets; the output keeps the coarse voxel
resolution (\cref{fig:supp_abl_part2}, \cref{fig:supp_abl_gen}), which shows that the generative refinement of
the agent's voxels, not the voxels alone, produces the final quality.

\paragraph{Construction.}
On the part task, Full is better than w/o Builder in all three metrics on both datasets, and
w/o Builder fails on three Tiny objects. On the 39 matched objects, w/o Builder is slightly ahead on CD, F-scores and ULIP-2-I because it copies the reference envelope exactly, but it contains every planned part in only 36 of the 40 objects and its boxes cut through neighboring parts (\cref{fig:supp_abl_part1}). Full keeps
envelope fidelity within these small margins while constructing complete parts.

\paragraph{Reviewer repair.}
The Reviewer changes the canvas only when it finds a concrete error, so 21 of the 40 generation outputs are identical
with and without repair. Repair lowers mean CD on all three benchmarks, with the clearest gains in F@5\% on generation
and voxel IoU on PartVerse; the remaining differences are small. Where it intervenes, it fixes visible defects such as
holes and missing or detached parts (\cref{fig:supp_abl_part2}, \cref{fig:supp_abl_gen}).

\begin{figure*}[p]
  \centering
  \captionsetup{skip=4pt}
  \includegraphics[width=\textwidth,height=0.965\textheight,keepaspectratio]{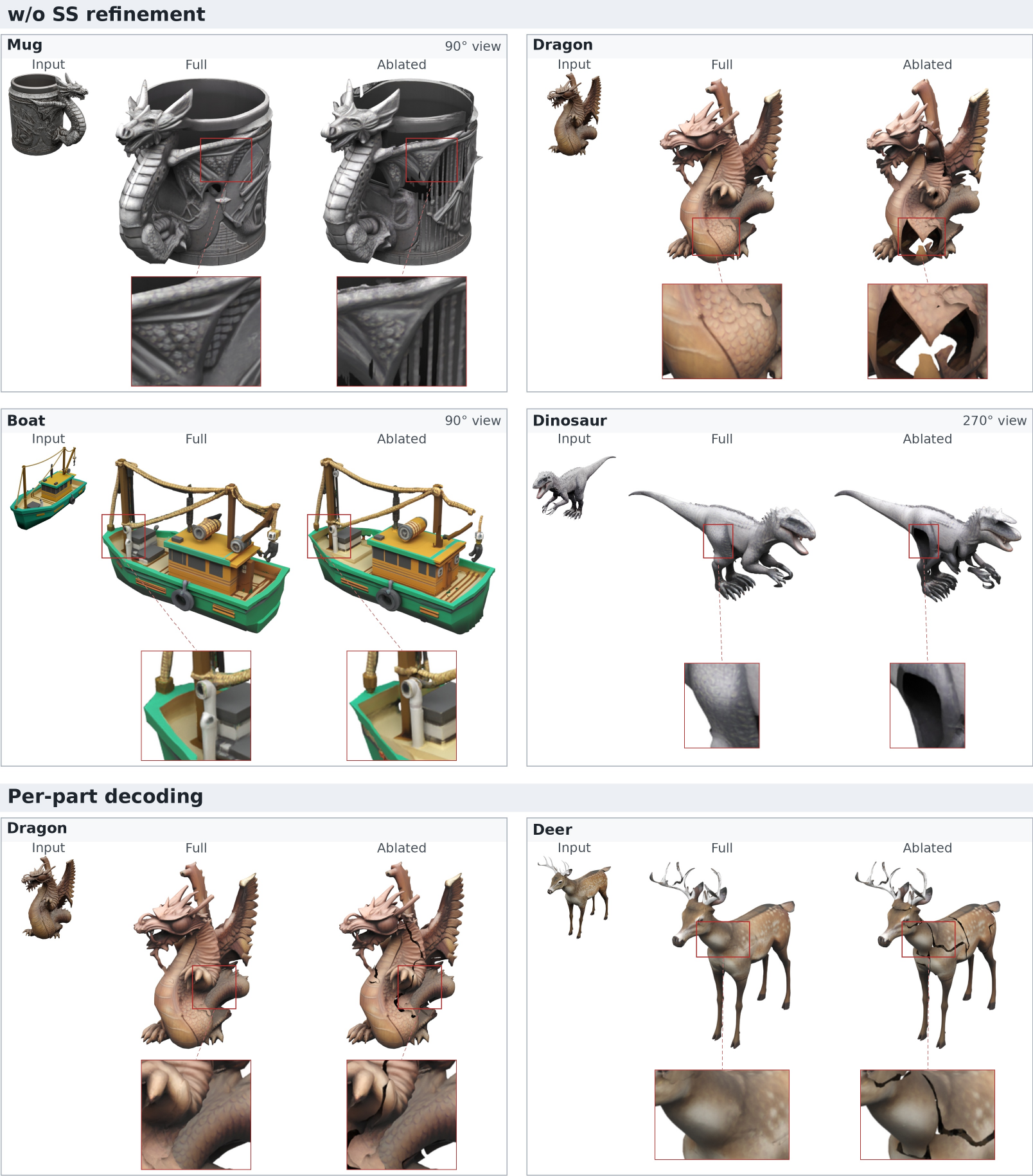}
  \caption{\textbf{Full-object generation ablations (2/2).}}
  \label{fig:supp_abl_gen2}
\end{figure*}

\paragraph{SS refinement.}
SS refinement lowers CD on all three benchmarks, most clearly on PartVerse and on generation, where F@1\% and F@5\% also
improve. Part IoU is essentially unchanged. Without it, thin and occluded surfaces of the decoded mesh open up
(\cref{fig:supp_abl_part2}, \cref{fig:supp_abl_gen2}).

\paragraph{Decoding.}
Per-part decoding raises part IoU by about one point at equal CD (\cref{tab:ablation_construction_decode}). We measure seams as
the distance between the closest points of two neighboring part surfaces at anchors sampled on their shared outer
boundary, in coarse-voxel units ($1/64$ of the grid). Fused decoding reduces this separation from 0.965 to 0.456
and is lower on all 40 generation objects; it also leaves
fewer stray fragments per part. The separation is visible as cracks along part boundaries
(\cref{fig:supp_abl_part2}, \cref{fig:supp_abl_gen2}). Fused decoding therefore gives the better trade-off
for assembled assets.

\paragraph{Qualitative comparisons.}
\Cref{fig:supp_abl_part1,fig:supp_abl_part2} show part-aware generation and
\cref{fig:supp_abl_gen,fig:supp_abl_gen2} full-object generation. Each panel compares Full with one ablation on
the same object. Both are rendered with one camera and identical settings,
by default the camera of the input image; where a defect is not visible from it, the camera is rotated about the
vertical axis by the stated angle. Red boxes mark the enlarged regions. Part outputs are placed in the ground-truth
frame with the evaluation alignment. Part colors follow the evaluation's matching to ground-truth parts; grey marks
unmatched parts and parts hidden in the input view. Generation outputs without the shape reference are rigidly
aligned to Full for display. Each ablation type has one group heading. Bordered examples show Input, Full and Ablated columns; part-aware
examples also show GT parts. Shape-reference comparisons emphasize overall shape changes without insets.
For the remaining examples, the same tight region is boxed in both outputs and enlarged by $2.5\times$ below,
with matching crop coordinates, scale and aspect ratio across Full and Ablated. Dashed red guides link each box to its enlargement.
The robot decoding pair uses the selected P042 shared SLat and part labels.

\paragraph{Part-aware examples.}
Without the shape reference, the bowl deepens and its flat foot becomes a ribbed stump, the motorcycle fairing swells,
the bearded figure's head becomes a large box ($90^\circ$ view), and the flowers' foliage contracts into a compact
cylinder (\cref{fig:supp_abl_part1}). Without the Builder, assigning reference voxels to the Planner's boxes cuts
through parts: the siege engine's front-wheel brace becomes a flat slab, most of the room is assigned to one part,
the pony's head merges into its mane, and the tree roots become a rectangular slab
(\cref{fig:supp_abl_part1}).

Without Reviewer repair, a large hole remains in the house roof ($90^\circ$ view) and the race car is missing a rear
wheel. Without SS refinement, the mech's gun collapses into a lump ($270^\circ$ view) and the muscular figure's collar
opens around the neck (\cref{fig:supp_abl_part2}). Without Bloom, the plant leaves and rocket fins remain blocky.
Per-part decoding leaves seams around the twin turret's base and holes around the robot's hip joints; fused decoding
closes these gaps (\cref{fig:supp_abl_part2}).

\paragraph{Full-object examples.}
Without the shape reference, the dragon's wings collapse into a thin sheet, while the robot's body shrinks and its
wing blades flatten (\cref{fig:supp_abl_gen}). Without Reviewer repair, the butterfly's wings separate and its head
is malformed, and a large hole remains in the mug wall (\cref{fig:supp_abl_gen}). Without Bloom, the deer's antlers
and legs remain blocky, as do the octopus's tentacles and suckers (\cref{fig:supp_abl_gen}).

Without SS refinement, the mug's rim and wall tear, the dragon's belly and dinosaur's flank develop holes, and the
boat's bulwark loses its rim (\cref{fig:supp_abl_gen2}). Per-part decoding leaves cracks along part boundaries on
the dragon and deer; fused decoding keeps these surfaces continuous (\cref{fig:supp_abl_gen2}).

\newsavebox{\suppPartSizingBox}
\newlength{\suppPartFigureWidth}
\sbox{\suppPartSizingBox}{\includegraphics[width=\textwidth,height=0.965\textheight,keepaspectratio]{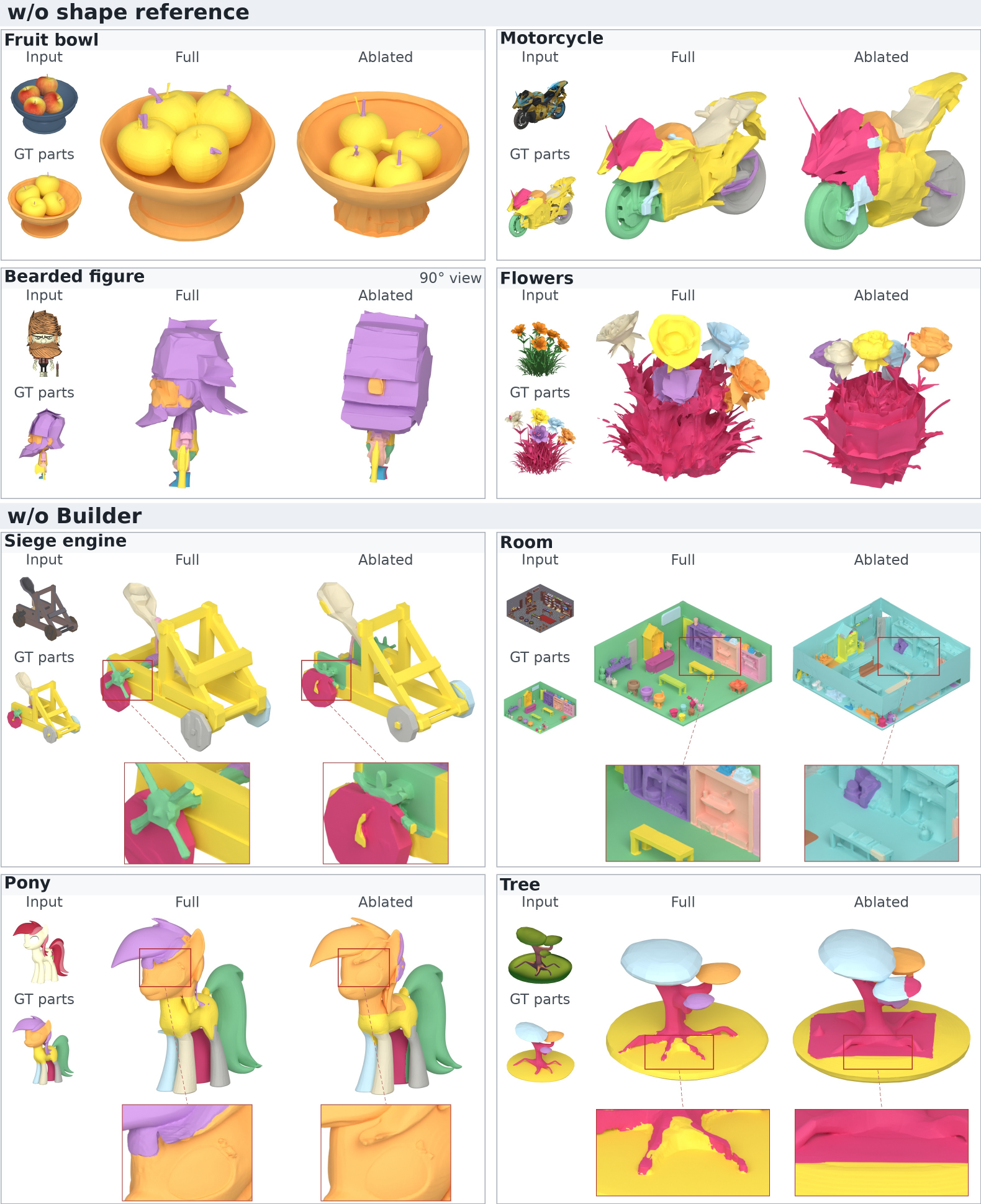}}
\setlength{\suppPartFigureWidth}{\wd\suppPartSizingBox}
\sbox{\suppPartSizingBox}{\includegraphics[width=\textwidth,height=0.965\textheight,keepaspectratio]{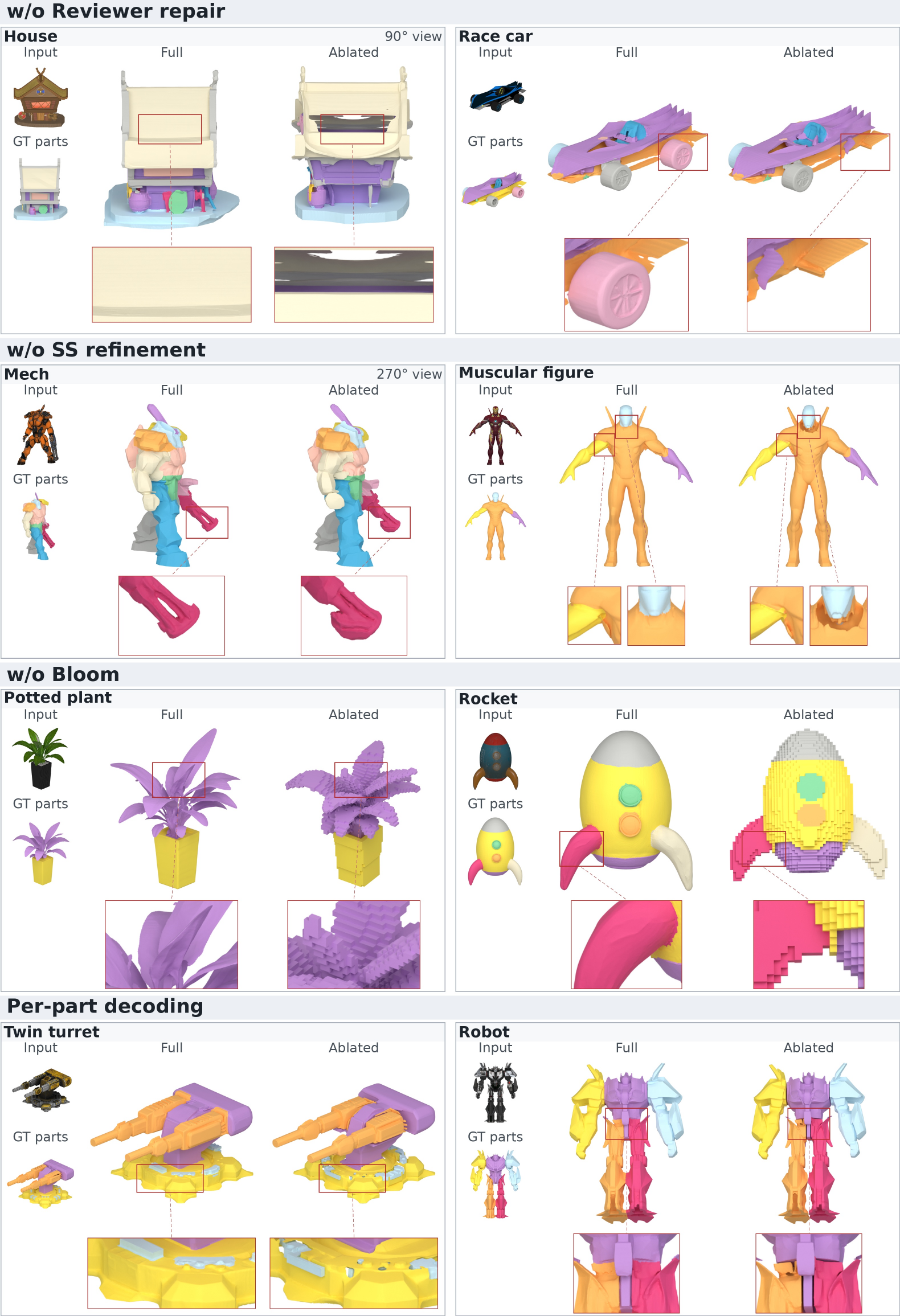}}
\ifdim\wd\suppPartSizingBox<\suppPartFigureWidth
  \setlength{\suppPartFigureWidth}{\wd\suppPartSizingBox}
\fi
\begin{figure*}[p]
  \centering
  \captionsetup{skip=4pt}
  \includegraphics[width=\suppPartFigureWidth]{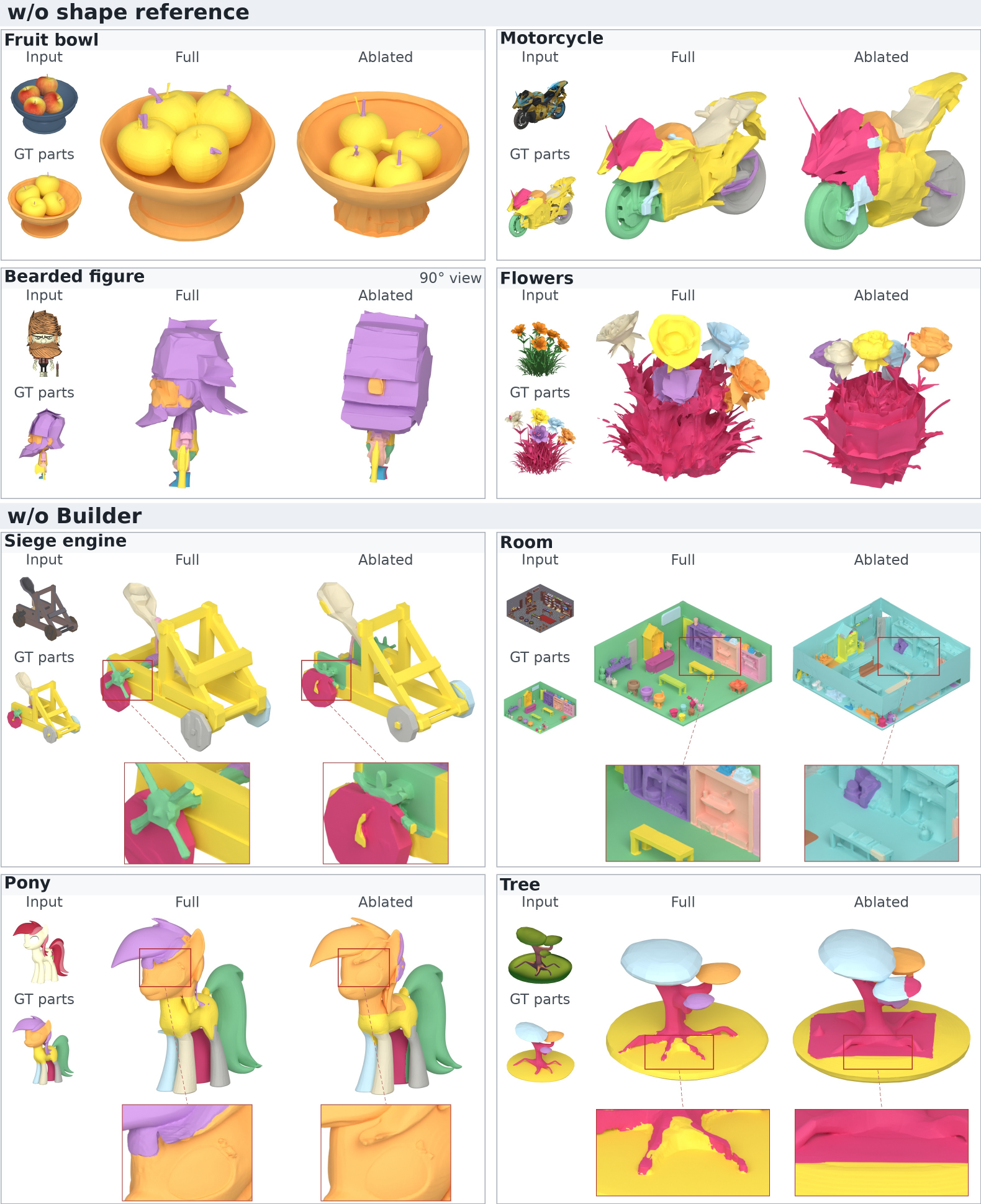}
  \caption{\textbf{Part-aware generation ablations (1/2).}}
  \label{fig:supp_abl_part1}
\end{figure*}

\begin{figure*}[p]
  \centering
  \captionsetup{skip=4pt}
  \includegraphics[width=\suppPartFigureWidth]{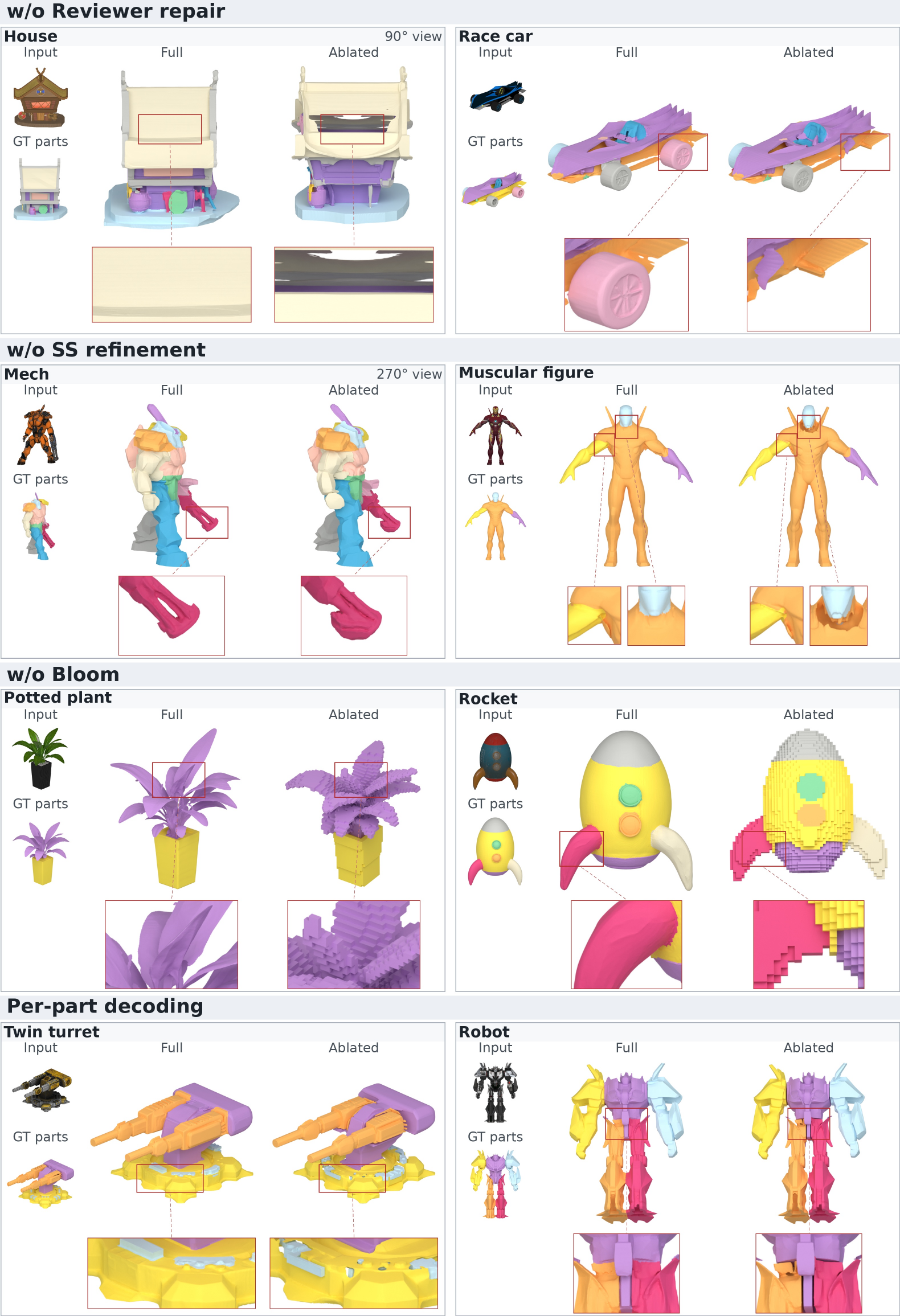}
  \caption{\textbf{Part-aware generation ablations (2/2).}}
  \label{fig:supp_abl_part2}
\end{figure*}

\section{Additional Full-Object Comparisons}
\label{sec:supp_gen_more}

\begin{figure*}[p]
  \centering
  \includegraphics[width=\textwidth]{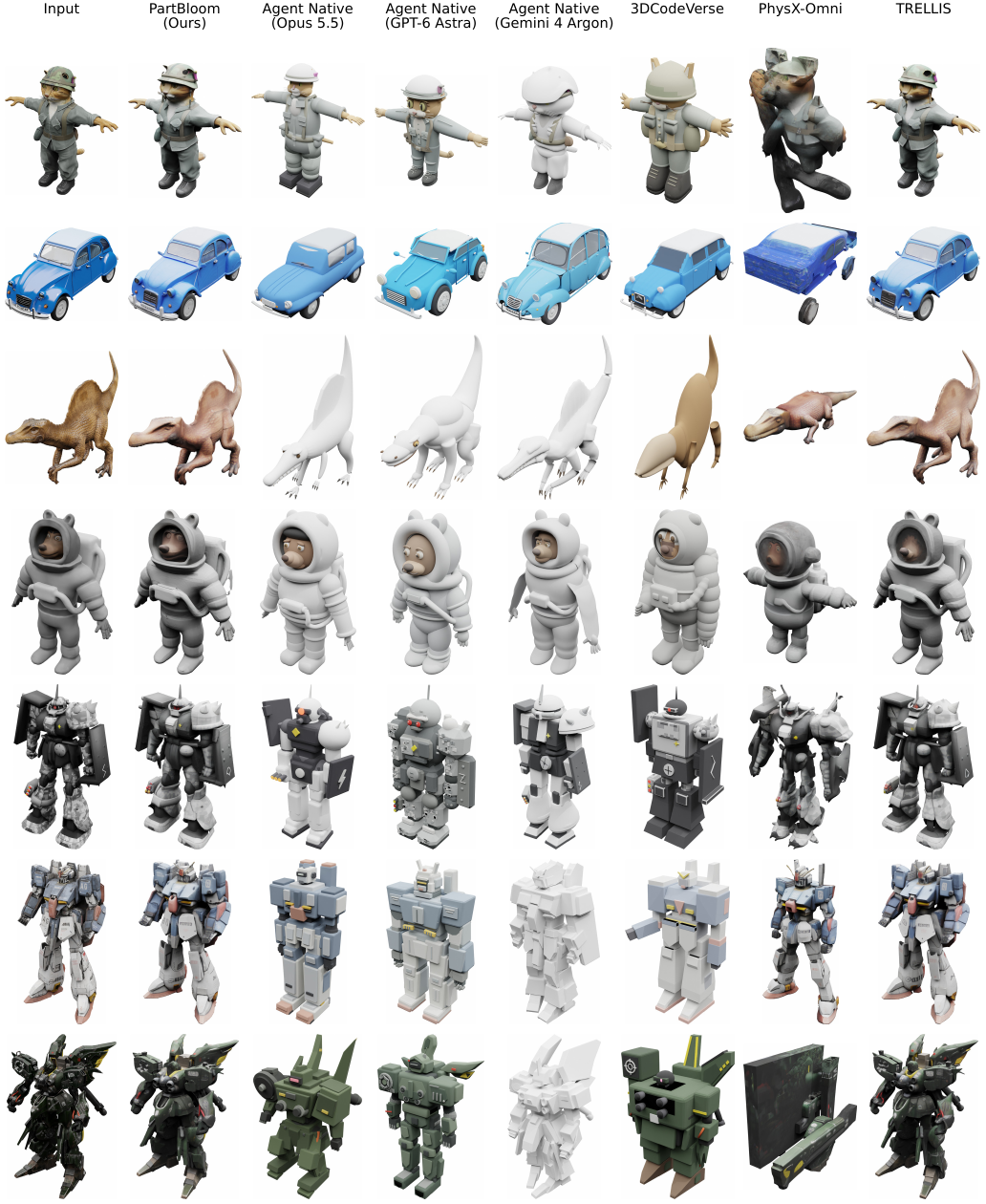}
  \vspace{-14pt}
  \caption{\textbf{Additional full-object generation results} on \genbench (1/2). All outputs are textured assemblies
  rendered with the camera and lighting of \cref{fig:gen_qualitative}.}
  \label{fig:supp_gen_more_1}
\end{figure*}

\begin{figure*}[p]
  \centering
  \includegraphics[width=\textwidth]{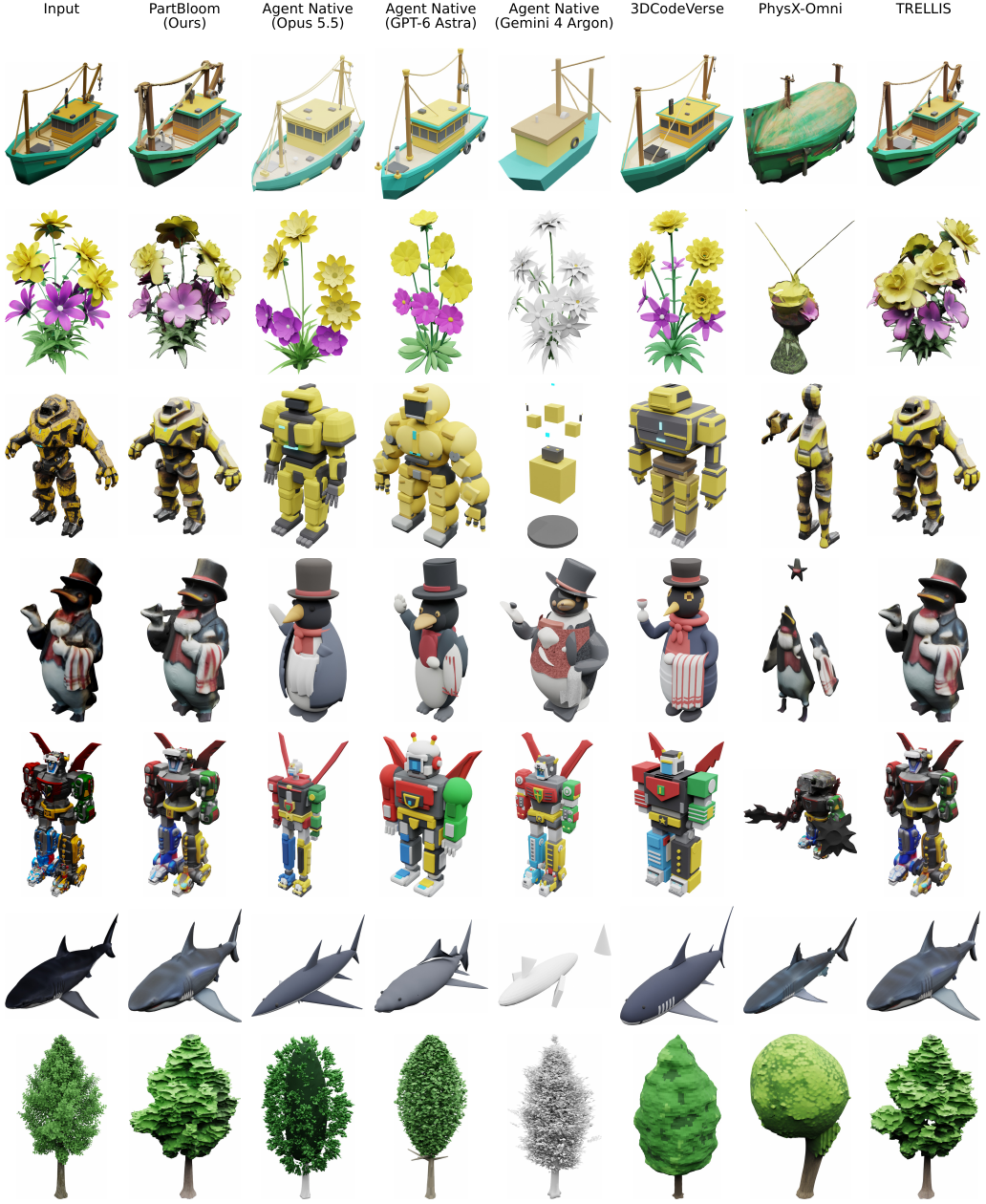}
  \vspace{-14pt}
  \caption{\textbf{Additional full-object generation results} on \genbench (2/2). Same settings as
  \cref{fig:supp_gen_more_1}.}
  \label{fig:supp_gen_more_2}
\end{figure*}

\Cref{fig:supp_gen_more_1,fig:supp_gen_more_2} extend \cref{fig:gen_qualitative} to fourteen further objects from
\genbench and show all seven methods of \cref{tab:gen}, including Agent Native with GPT-6 Astra and Gemini~4 Argon.
Rendering follows \cref{fig:gen_qualitative}: one camera matching the input view, shared lighting, and the material
standardization of \cref{sec:supp_render}. Outputs are only rotated about the vertical axis where needed so that
their front faces the camera, and are otherwise shown as generated.

\section{Additional Part-Level Comparisons}
\label{sec:supp_part_qualitative}

\begin{figure*}[p]
  \centering
  \includegraphics[page=1,width=\textwidth]{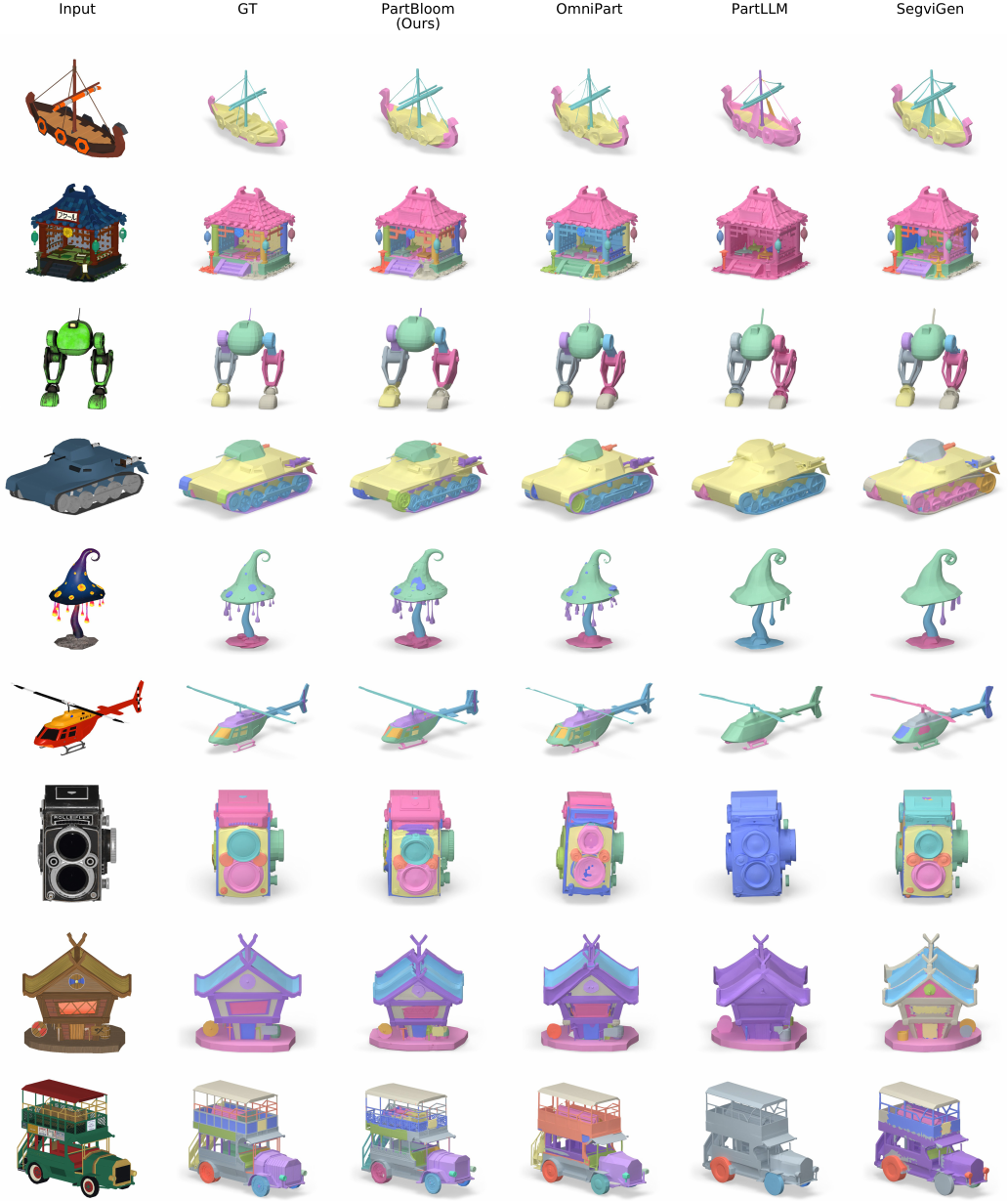}
  \caption{\textbf{Additional assembled part-aware results (1/3).}
  The part colors show the decomposition while the parts remain in their assembled positions.}
  \label{fig:supp_part_assembly_1}
\end{figure*}

\begin{figure*}[p]
  \centering
  \includegraphics[page=2,width=\textwidth]{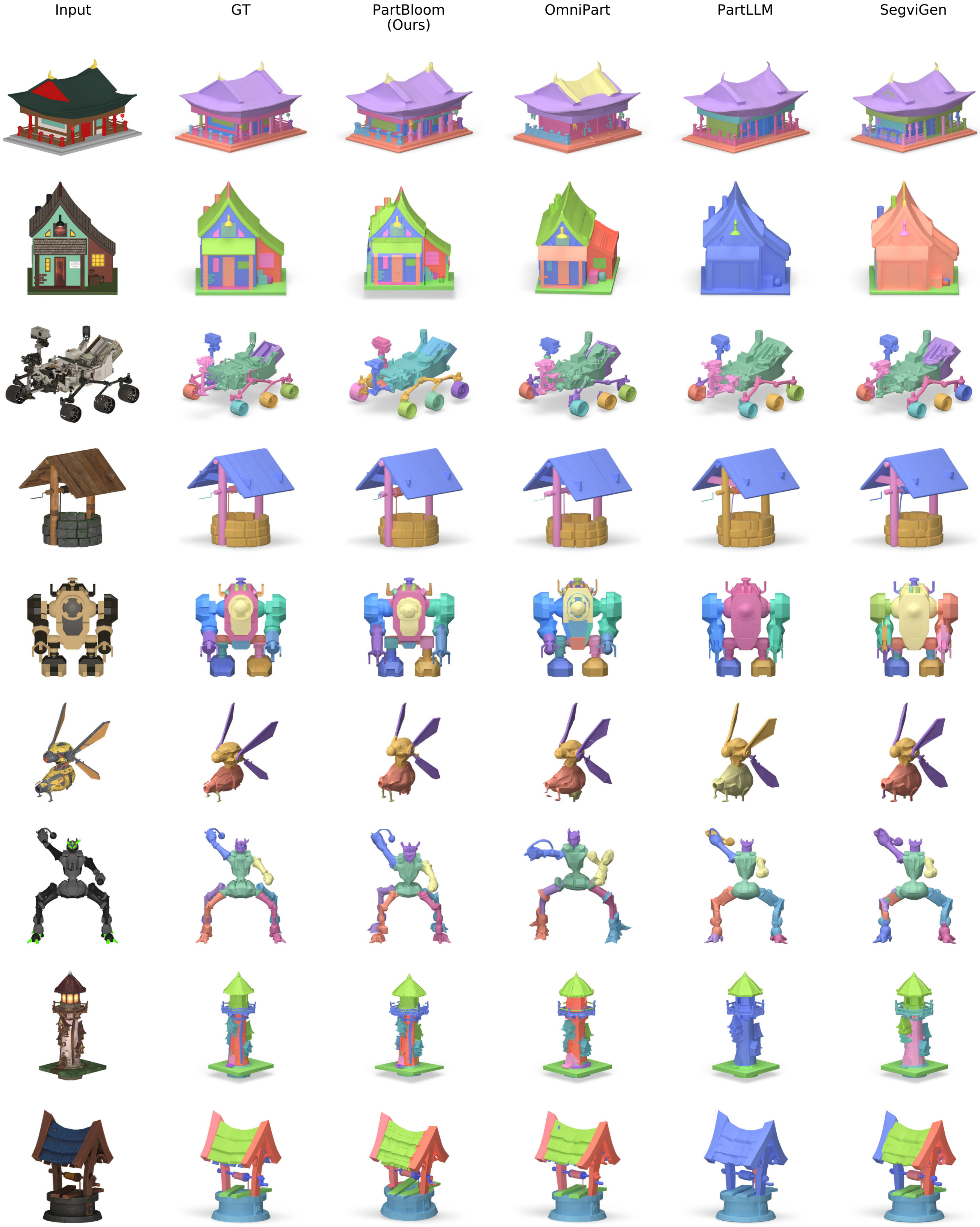}
  \caption{\textbf{Additional assembled part-aware results (2/3).}
  The columns follow the order in \cref{fig:supp_part_assembly_1}.}
  \label{fig:supp_part_assembly_2}
\end{figure*}

\begin{figure*}[p]
  \centering
  \includegraphics[page=3,width=\textwidth]{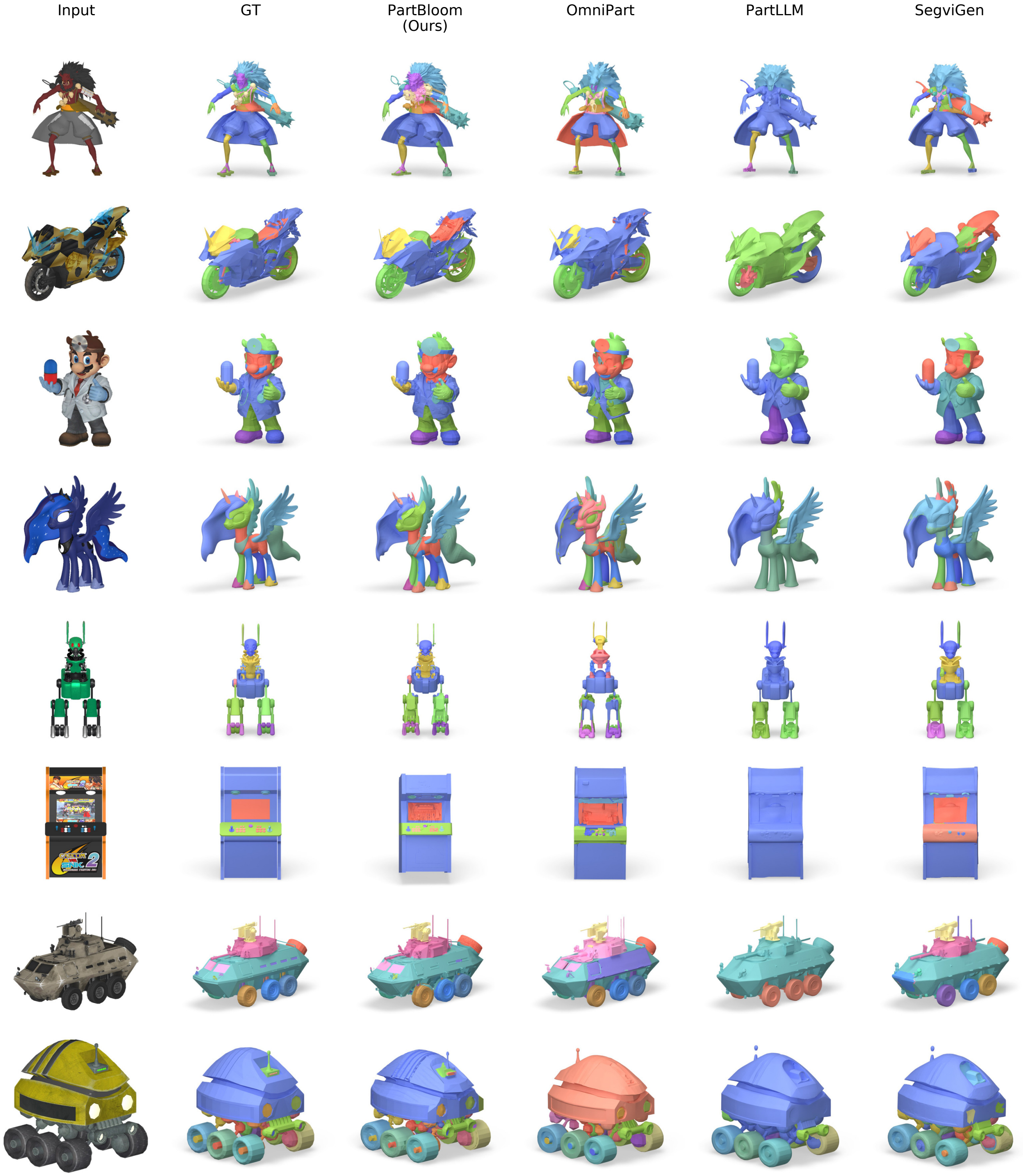}
  \caption{\textbf{Additional assembled part-aware results (3/3).}}
  \label{fig:supp_part_assembly_3}
\end{figure*}

\begin{figure*}[p]
  \centering
  \includegraphics[page=1,width=\textwidth]{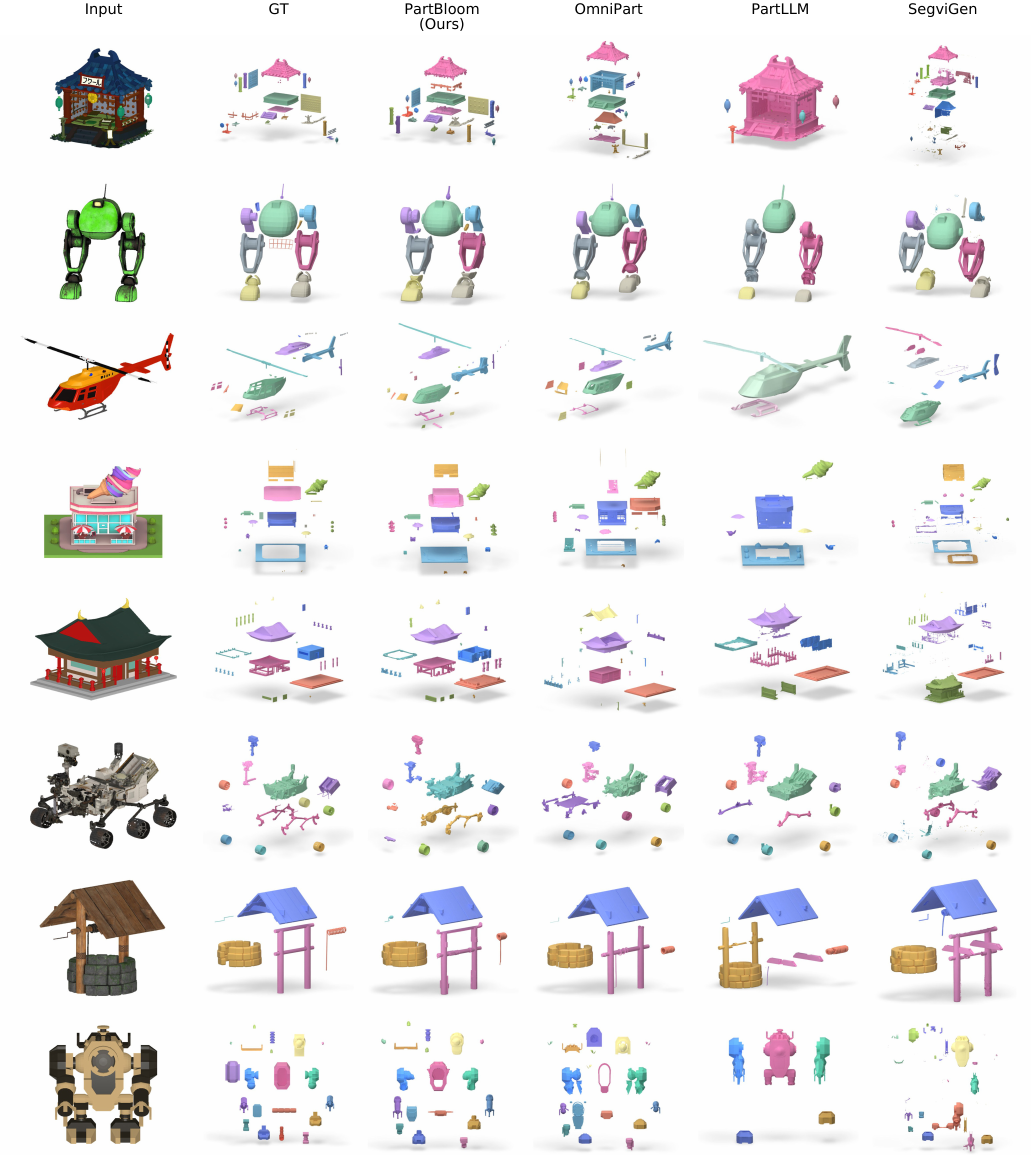}
  \caption{\textbf{Exploded part-aware results (1/2).}
  The Input column shows the original conditioning image. The remaining columns show the parts in a separated view.}
  \label{fig:supp_part_exploded_1}
\end{figure*}

\begin{figure*}[p]
  \centering
  \includegraphics[page=2,width=\textwidth]{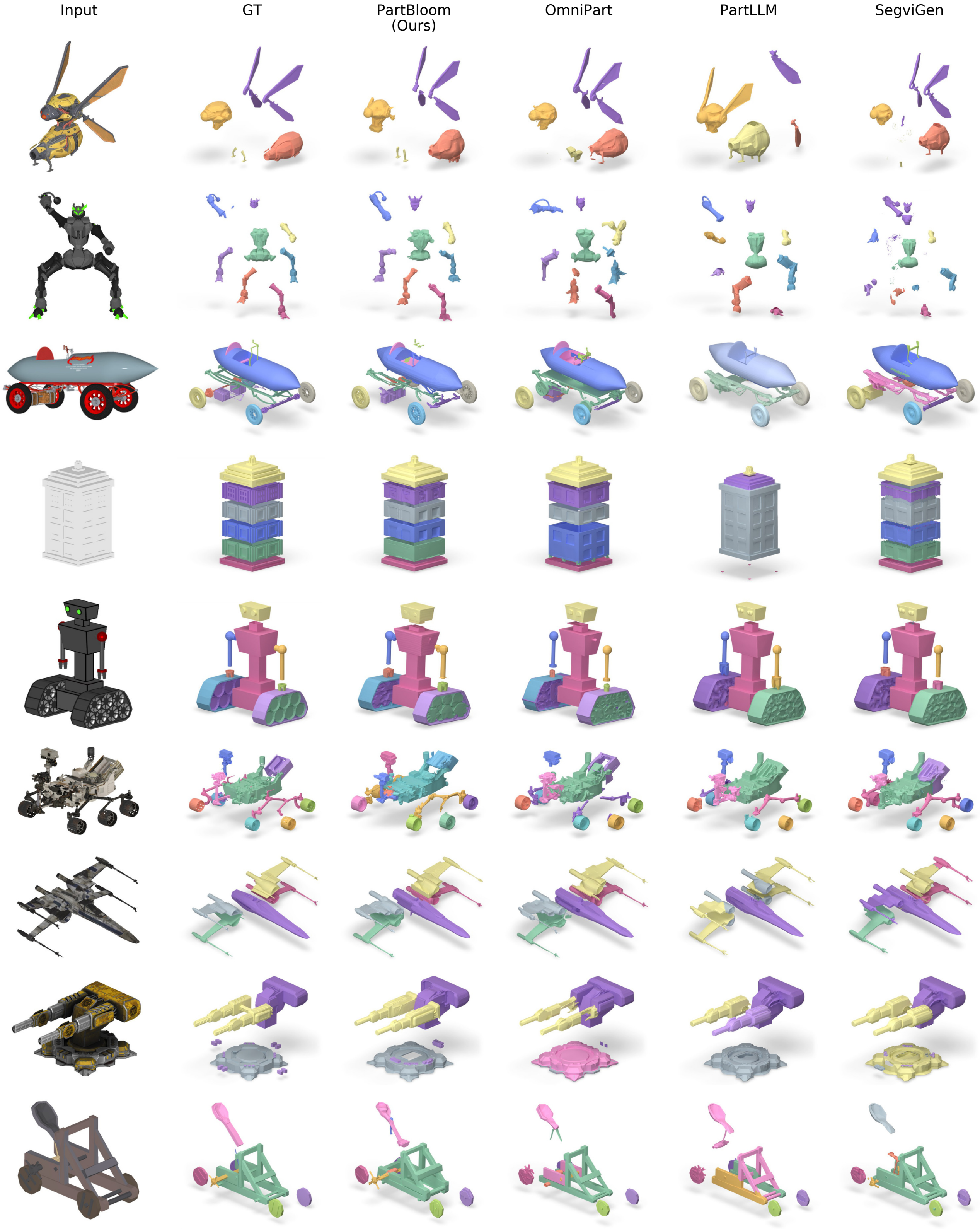}
  \caption{\textbf{Exploded part-aware results (2/2).}}
  \label{fig:supp_part_exploded_2}
\end{figure*}

\Cref{fig:supp_part_assembly_1,fig:supp_part_assembly_2,fig:supp_part_assembly_3}
extend the part-aware comparison in \cref{fig:qualitative} with assembled views of selected examples.
\Cref{fig:supp_part_exploded_1,fig:supp_part_exploded_2} show exploded views, which separate
the parts spatially to make the decomposition easier to inspect. Each row shows an input image,
the ground-truth (GT) reference, PartBloom, OmniPart, PartLLM, and SegviGen.
Colors denote different parts within each rendering.

\section{Refinement Backbones}
\label{sec:supp_backbones}

\begin{figure*}[tp]
\centering
\includegraphics[page=1,width=\linewidth]{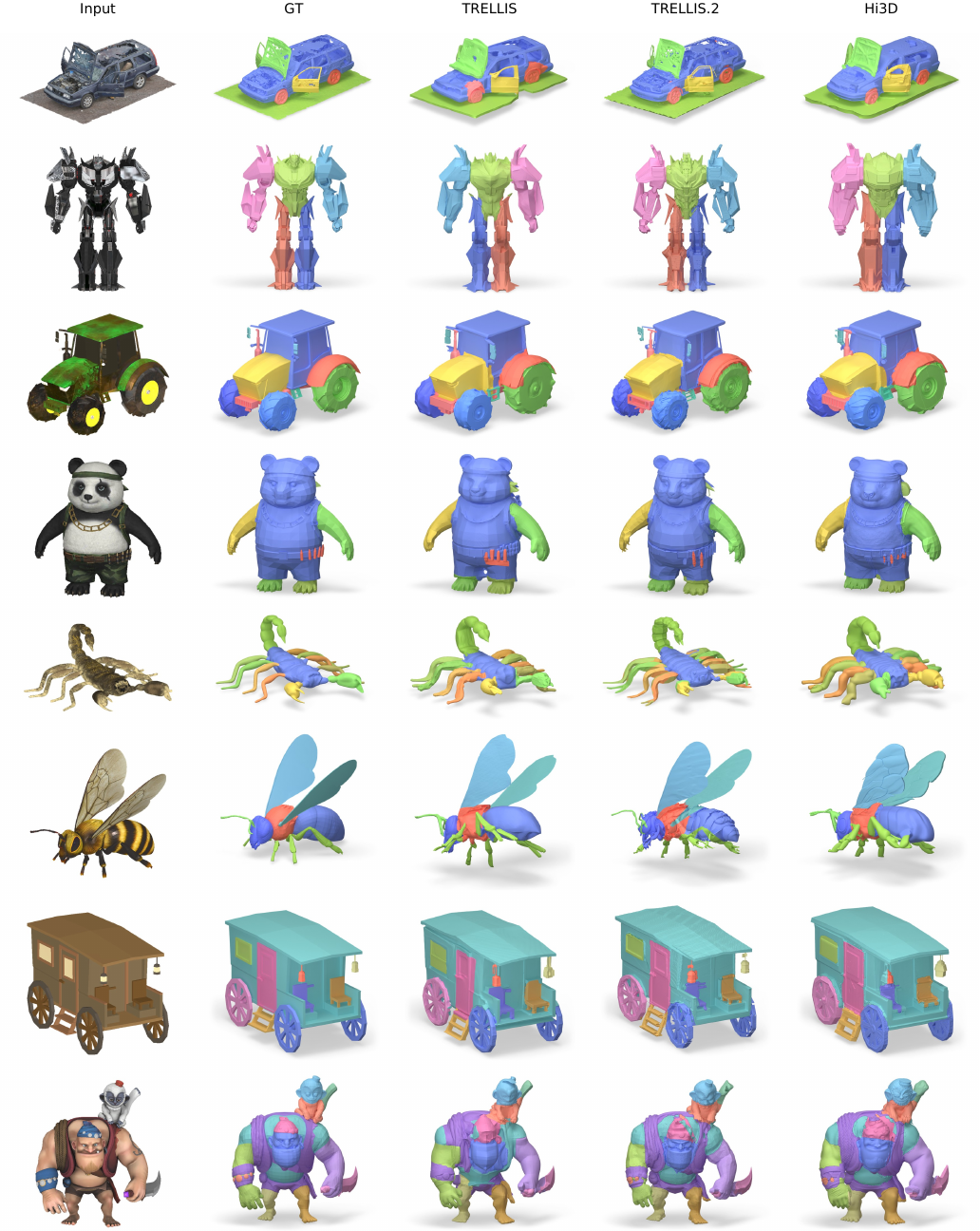}
\caption{\textbf{\ours with different refinement backbones (1/2).} Colors denote parts.}
\label{fig:supp_backbone_1}
\end{figure*}

\begin{figure*}[tp]
\centering
\includegraphics[page=2,width=\linewidth]{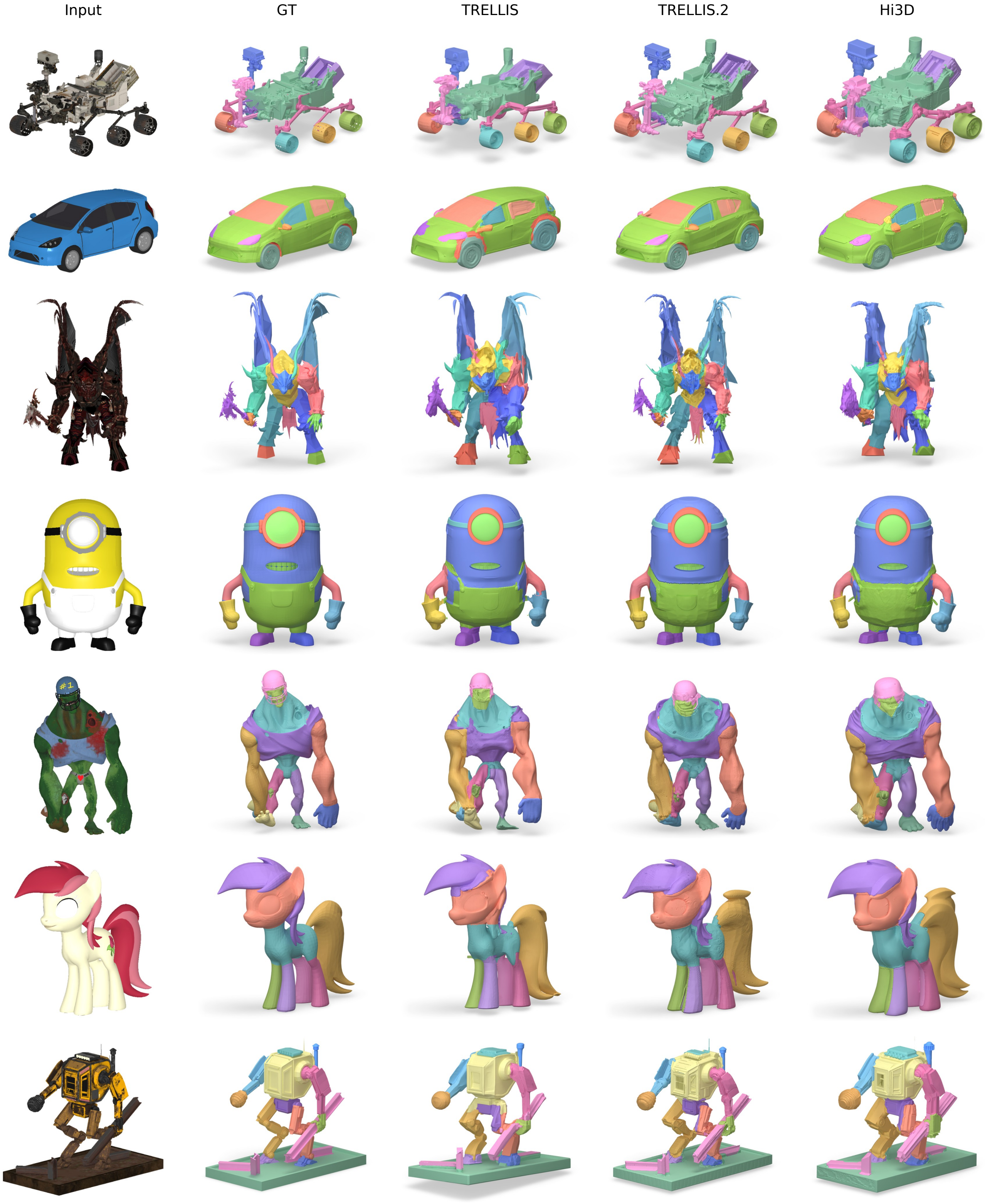}
\caption{\textbf{\ours with different refinement backbones (2/2).} The columns follow \cref{fig:supp_backbone_1}.}
\label{fig:supp_backbone_2}
\end{figure*}

The part volumes that \ours constructs are refined by a generative model, which is TRELLIS~\cite{trellis} in the main
experiments. The interface is a labeled sparse voxel structure, so the refinement model can be exchanged.
\Cref{fig:supp_backbone_1,fig:supp_backbone_2} show 15 objects with the refinement model
replaced by TRELLIS.2~\cite{trellis2} and Hi3D v1.0~\cite{hi3d}, next to the TRELLIS results. Each row shows the input
image, the ground-truth (GT) parts, and \ours with the three backbones, rendered from the input view. A part matched to
a GT part takes its color. The stronger backbones mainly add surface detail; the part layout follows the agent's
construction with all three.

\section{Limitations}
\label{sec:supp_limitations}

\paragraph{Cost and latency.}
\ours runs a multi-turn agent with a proprietary LLM before generative refinement, taking about 11~minutes per object in
our recorded runs (\cref{tab:supp_runtime}), far longer than a single feed-forward pass of the underlying generator, and
it incurs LLM API cost. Distilling the planning and construction behavior into a smaller or open model is a natural
next step.

\paragraph{Dependence on the shape reference.}
The agent constructs parts against a single-view TRELLIS reconstruction. Although the reference is soft, it supplies
the extent of the object along the viewing direction, and removing it causes the largest loss in our ablations
(\cref{tab:supp_ablation_part,tab:supp_ablation_gen}). When the reference misjudges unseen geometry, the agent can only partially correct it from the
image and the renders.

\paragraph{Part representation.}
Every part is a single face-connected component on the $64^3$ grid, and walls are at least two voxels thick. Semantic
parts that consist of separate pieces must be split or merged, and structures thinner than the grid resolution are
recovered only by the refinement stage, which may smooth or miss them. A finer or adaptive structure representation
would relax both constraints.

\section{Future Work}
\label{sec:supp_future_work}
Future work could extend explicit part construction to the reconstruction of articulated and simulation-ready assets by estimating joint axes and limits, collision geometry, and physical properties for individual parts~\cite{shen2026gaussianartunifiedmodelinggeometry,huang2026arthoiarticulatedhumanobjectinteraction,lyu2026rfwaagenticproceduralgeneration,guo2026rfwseverydaydeformableobjects,weng2026rfwwscalingphysicalasset,physxomni,cao2025physxanythingsimulationreadyphysical3d,cao2025physx3dphysicalgrounded3dasset,zhou2026articraftagenticscalablearticulated,chen2024urdformerpipelineconstructingarticulated}.
The same approach could scale from individual assets to voxel- or instance-based generation and editing of 3D and 4D scenes, with explicit control over object placement and motion~\cite{ye2025gsocc3dscalingvisiononlyoccupancy,xu2025cruisecooperativereconstructionediting,shuai2026gennav,li2026genncap,chen2026enginenativeeditable3dworld,chen2026videoworldturningmonocular,xia2026sagescalableagentic3d,pfaff2026scenesmithagenticgenerationsimulationready,he2026neoworldproprogramminginteractivescenes,gui2026worldsmithunifiedagentic3d}.
These assets and scenes could provide synthetic data for training 3D and 4D generation and reconstruction models, as well as controllable environments for training and evaluation in embodied AI, autonomous driving, and film production~\cite{wang2026unifyingappearancecodesbilateral,zhang2024droneassistedroadgaussiansplatting,zhang2026dexoraopensourcevlahighdof,liu2025lightxgenerative4dvideo,cui2026liberosafetycomprehensivebenchmarkphysical,xu2025diffusionknowstransparencyrepurposing,xiao2026controllableradarsimulationwaveform,zhang2026plugandplaytrafficelementawareness,yang2026orv4doccupancycentricrobot,li2025unisceneunifiedoccupancycentricdriving,chen2025robotwin20scalabledata,chen2026robodojounifiedsimandrealbenchmark,liu2026robouniverse10kscalingeraagentic,liu2023liberobenchmarkingknowledgetransfer,ranawaka2026simfoundrymodularautomatedscene,wu2023marsinstanceawaremodularrealistic,yang2024drivearenaclosedloopgenerativesimulation,xia2024video2gamerealtimeinteractiverealistic,bruce2024geniegenerativeinteractiveenvironments,he2026matrixgame20opensourcerealtime}.

\end{document}